\documentclass{article}

\usepackage[dvipsnames,table]{xcolor}
\usepackage[utf8]{inputenc}
\usepackage[T1]{fontenc}
\usepackage{microtype}
\usepackage{graphicx}
\usepackage{subcaption}
\usepackage{booktabs}
\usepackage{hyperref}
\usepackage{tabularx}

\usepackage[preprint]{icml2026}

\newcommand{\methodabbr}{TETHER}

\newcommand{\componentoneabbr}{S-AEV}

\newcommand{\componenttwoabbr}{C-SSU}

\usepackage{amsmath,amssymb,mathtools,amsthm,bm}
\usepackage{nicefrac,xspace,seqsplit}
\usepackage{algorithm}
\usepackage{algorithmic}
\usepackage{array,multirow,makecell,threeparttable}
\usepackage[export]{adjustbox}
\usepackage{pifont}
\usepackage{enumitem}
\usepackage{listings}
\usepackage{xurl}
\usepackage[skins,breakable]{tcolorbox}
\usepackage[algo2e,ruled,vlined]{algorithm2e}
\usepackage[capitalize,noabbrev]{cleveref}
\graphicspath{{pictures/}}

\definecolor{ada_blue}{RGB}{0,205,205}
\definecolor{glt_red}{RGB}{109,205,255}
\definecolor{MorandiBlue}{RGB}{118,134,146}
\definecolor{demphcolor}{RGB}{144,144,144}
\definecolor{mygray}{gray}{0.4}
\definecolor{autopurple}{HTML}{7030A0}
\definecolor{dyna_yellow}{HTML}{BF9000}
\definecolor{adaptive_blue}{HTML}{0070C0}
\definecolor{darkgrey}{RGB}{120,120,120}
\definecolor{mygrey}{RGB}{200,200,200}
\definecolor{myblue}{HTML}{00CDCD}
\definecolor{champagne}{rgb}{0.97,0.91,0.81}
\definecolor{darksalmon}{rgb}{0.91,0.59,0.48}
\definecolor{emerald}{rgb}{0.31,0.78,0.47}
\definecolor{green(pigment)}{rgb}{0.0,0.65,0.31}
\definecolor{amaranth}{rgb}{0.9,0.17,0.31}
\definecolor{iris}{rgb}{0.35,0.31,0.81}
\definecolor{uu}{rgb}{0.95,0.51,0.51}
\definecolor{boxgreen}{RGB}{45,125,104}
\definecolor{boxbg}{RGB}{248,251,250}
\definecolor{spirodiscoball}{rgb}{0.06,0.75,0.99}
\definecolor{cadetblue}{RGB}{95,158,160}
\definecolor{keywordcolor}{RGB}{178,34,34}
\definecolor{customgreen}{HTML}{667B5B}
\definecolor{customblue}{HTML}{BCCCEA}
\definecolor{lightgray}{gray}{0.9}
\definecolor{deepgray}{gray}{0.8}

\DeclareRobustCommand{\oursabbr}{{\fontfamily{lmtt}\selectfont\textbf{\methodabbr}}\xspace}

\newcommand{\oneabbr}{\componentoneabbr\xspace}

\newcommand{\twoabbr}{\componenttwoabbr\xspace}
\newcommand{\tool}[1]{\texttt{#1}}

\makeatletter
\DeclareRobustCommand\onedot{\futurelet\@let@token\@onedot}
\def\@onedot{\ifx\@let@token.\else.\null\fi\xspace}
\makeatother

\newcolumntype{I}{!{\vrule width 1pt}}
\newcommand{\thickhline}{\noalign{\hrule height 1pt}}

\theoremstyle{plain}

\theoremstyle{definition}

\theoremstyle{remark}

\crefname{assumption}{Assumption}{Assumptions}
\crefname{proposition}{Proposition}{Propositions}
\crefname{algorithm}{Algorithm}{Algorithms}
\crefname{algocf}{Algorithm}{Algorithms}

\newif\ifdraftcomments
\draftcommentstrue

\newtcolorbox{paperbox}[1]{enhanced,breakable,
  colback=boxbg,colframe=boxgreen,boxrule=0.7pt,arc=2mm,
  left=2mm,right=2mm,top=2mm,bottom=2mm,
  before skip=6pt,after skip=6pt,title={#1},fonttitle=\small\bfseries}
\newtcolorbox{insightbox}{enhanced,breakable,
  colback=gray!8,frame hidden,boxrule=0pt,sharp corners,
  borderline west={2pt}{0pt}{gray},left=8pt,right=8pt,top=6pt,bottom=6pt}
\lstdefinestyle{papercode}{basicstyle=\ttfamily\footnotesize,
  keywordstyle=\color{keywordcolor},commentstyle=\color{customgreen},
  stringstyle=\color{adaptive_blue},breaklines=true,columns=fullflexible,
  keepspaces=true,showstringspaces=false,frame=single,rulecolor=\color{mygrey}}
\SetCommentSty{mycommfont}

\DeclareRobustCommand{\supportFull}{\tikz[baseline=-0.55ex]{\fill (0,0) circle (0.65ex);}}
\DeclareRobustCommand{\supportPartial}{\tikz[baseline=-0.55ex]{\fill (0,0) -- (90:0.65ex) arc (90:270:0.65ex) -- cycle;\draw[line width=0.45pt] (0,0) circle (0.65ex);}}
\DeclareRobustCommand{\supportNone}{\tikz[baseline=-0.55ex]{\draw[line width=0.45pt] (0,0) circle (0.65ex);}}

\icmltitlerunning{Don't Summarize, Tether: Breaking Epistemic Decoupling in Long-Horizon Search Agents}

\begin{document}
\twocolumn[
  \icmltitle{Don't Summarize, Tether: \\Breaking Epistemic Decoupling in Long-Horizon Search Agents}

\icmlsetsymbol{lead}{\textdagger}
\icmlsetsymbol{corresponding}{*}

\begin{icmlauthorlist}
  \icmlauthor{Fengyuan Ran}{pku}
  \icmlauthor{Chao Yang}{cuhksz}
  \icmlauthor{Ziyan Yang}{jd}
  \icmlauthor{Haoyu Yao}{pku}
  \icmlauthor{Chenguo Lin}{pku}
  \icmlauthor{Ke Sun}{jd,lead}
  \icmlauthor{Minghui Zhou}{pku,corresponding}
\end{icmlauthorlist}

\icmlaffiliation{pku}{Peking University, Beijing, China}
\icmlaffiliation{cuhksz}{The Chinese University of Hong Kong, Shenzhen, China}
\icmlaffiliation{jd}{JD.com, Beijing, China}
  \icmlcorrespondingauthor{Minghui Zhou}{zhmh@pku.edu.cn}
  \icmlkeywords{Machine Learning, ICML}
  \vskip 0.3in
]

\printAffiliationsAndNotice{%
  \textsuperscript{\textdagger}Project Leader.\quad
  \textsuperscript{*}Corresponding Author.\quad
}
\begin{abstract}
Long-horizon search agents must synthesize evidence across documents within bounded context windows, where eviction can remove decision-critical details.
Revisiting trajectories across existing paradigms, we find that agents can answer correctly while losing supporting evidence or retrieve the correct documents while answering incorrectly.
We term this disconnect epistemic decoupling and identify two underlying failure modes. Evidence evaporation occurs when lossy summarization discards source qualifiers, while hypothesis contamination occurs when unscoped histories carry stale judgments across candidate switches.
We propose \oursabbr{}, an evidence-tethered framework that preserves access to source evidence after eviction while confining judgments to the active candidate.
\emph{Source-Anchored Evidence Views} (S-AEV) separates active evidence from persistent pointers to verified spans, enabling exact recovery of evicted passages.
\emph{Candidate-Scoped State Updates} (C-SSU) binds the verification state to the active candidate, resetting stale assessments and citations upon candidate switches.
Across three benchmarks and two backbones, \oursabbr{} outperforms seven baselines in both accuracy and evidence grounding.
On DeepSeek-V4.1-Flash, it surpasses the strongest respective baselines by $32.99$ percentage points in BrowseComp-Plus accuracy and $20.35$ points in MuSiQue-Ans support F1, with ablations confirming post-eviction recovery and zero stale-pointer leakage.
\end{abstract}

\section{Introduction}
\label{sec:intro}
\begin{figure}[t]
\centering
\includegraphics[width=\columnwidth,keepaspectratio]{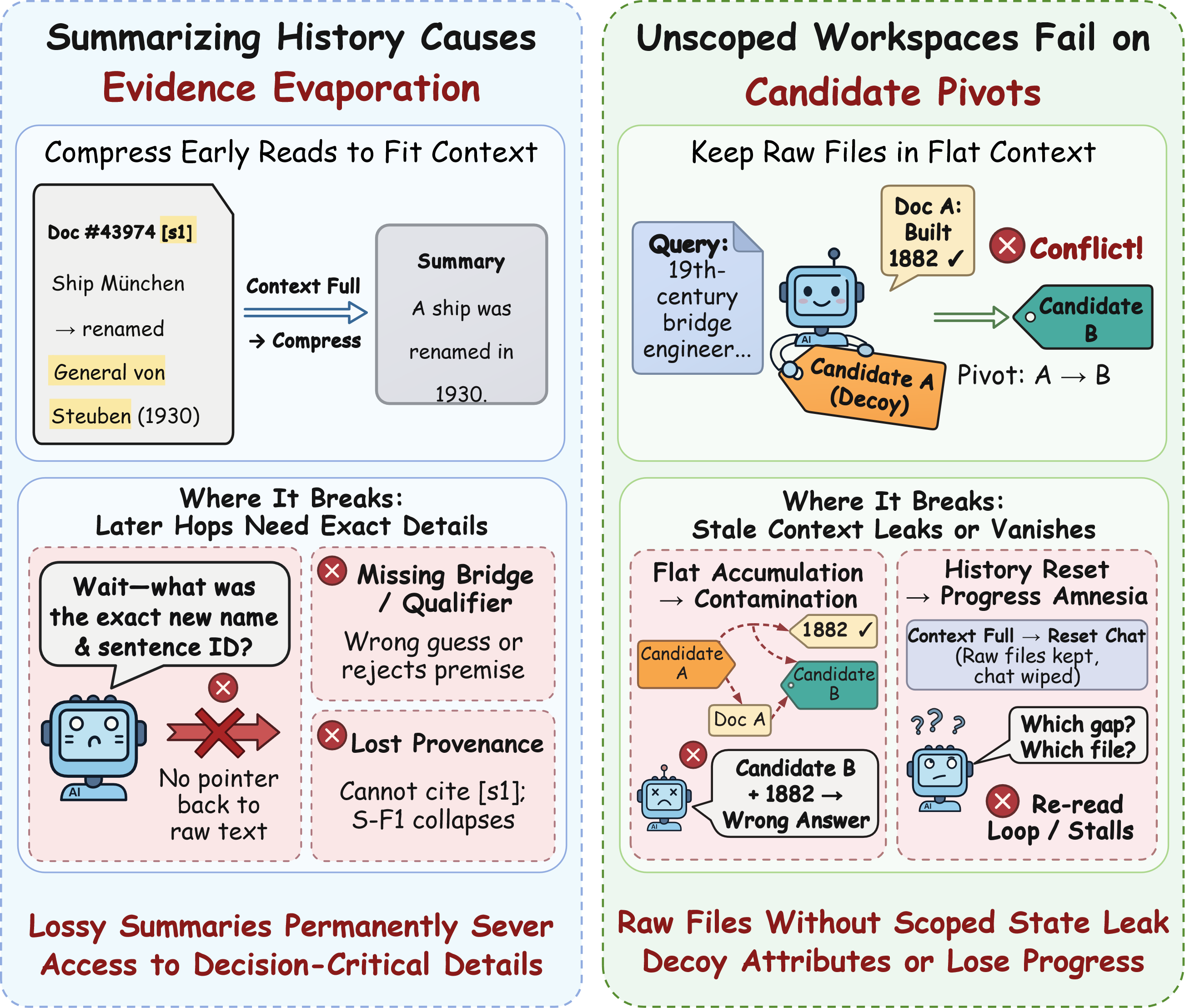}
\vspace{-0.8em}
\caption{\small \textbf{Two failure modes underlying epistemic decoupling.}
\textbf{Left (Evidence evaporation).} Lossy summaries discard exact bridge entities, qualifiers, and source identifiers without preserving access to original passages.
\textbf{Right (Hypothesis contamination).} Unscoped histories propagate stale judgments across candidate switches, while indiscriminate resets erase verification progress.}
\label{fig:motivation}
\vspace{-1em}
\end{figure}

Long-horizon search agents rely on iterative retrieval and cross-document verification to resolve complex queries.
A central challenge is preserving decision-critical details whose relevance becomes apparent only after subsequent retrieval steps.
For instance, identifying the military affiliation of a ship's namesake requires discovering that the ship launched as \textit{M\"unchen} was renamed \textit{General von Steuben}.
As shown in \cref{app:case-study}, missing this connection can lead an agent to reject a valid question as having a false premise.
As repeated searches and full-text reads fill bounded context windows, agents must evict earlier observations while verification is unfolding.
Even when relevant passages remain accessible, language models attend unevenly across long contexts~\citep{lostmiddle} and can answer incorrectly despite sufficient evidence~\citep{sufficient}.

Existing agents manage growing interaction histories through interleaved reasoning and retrieval~\citep{react,ircot,search}, observation compression~\citep{memsearch,acon}, or external document workspaces~\citep{drdci}.
Revisiting trajectories across these paradigms reveals a recurring disconnect between evidence grounding and answer correctness, which we term \textit{epistemic decoupling}.
Agents can answer correctly while losing verifiable support, or fail despite retrieving the relevant documents.
For example, in a BrowseComp-Plus investigation detailed in \cref{app:case-study}, DR-DCI retrieves $83\%$ of the gold evidence documents yet terminates without producing an answer.
These observations motivate a central question concerning both evidence accessibility and judgment validity.

\begin{paperbox}{Research Question}
\textit{How can long-horizon search agents jointly preserve \textbf{evidence fidelity} across context evictions and \textbf{hypothesis isolation} across candidate switches?}
\end{paperbox}

As illustrated in \cref{fig:motivation}, our trajectory analysis traces epistemic decoupling to two complementary failure modes.
When compressing earlier observations, agents must anticipate which details will matter before subsequent retrieval reveals their relevance.
Lossy summaries can therefore discard essential bridge entities, qualifiers, and source identifiers.
Once the original passages are evicted, these omissions can prevent subsequent recovery of decision-critical evidence, a failure mode we term \textit{evidence evaporation}.
This motivates our first core query:
\hypertarget{Q1}{\textbf{\uppercase\expandafter{\romannumeral1})}}
\textbf{\textit{How can an agent preserve exact, provenance-verified access to evicted passages while keeping its active context compact?}}
Preserving source passages alone, however, cannot determine which judgments remain valid as hypotheses evolve.
Unscoped histories can carry assessments from rejected candidates into subsequent reasoning, causing \textit{hypothesis contamination}.
Conversely, resetting the entire history can erase unresolved verification gaps and planned rereads alongside stale judgments.
This tension raises our second core query:
\hypertarget{Q2}{\textbf{\uppercase\expandafter{\romannumeral2})}}
\textbf{\textit{How can an agent selectively invalidate candidate-specific judgments while preserving verification progress across context boundaries?}}
Together, these queries yield three requirements for evidence-tethered investigation.

\begin{paperbox}{Evidence-Tethered Investigation}
\textbf{Fidelity} preserves verbatim, provenance-verified access to source passages after eviction.
\textbf{Isolation} confines evidence assessments to the active candidate.
\textbf{Continuity} links unresolved verification gaps to source locations so interrupted verification can resume.
\end{paperbox}

To mitigate epistemic decoupling, we propose \oursabbr{}, an evidence-tethered investigation framework built on the principle that source evidence persists throughout, while judgments remain scoped to the active hypothesis.
The framework couples pass-by-reference evidence tethering with lexically scoped state management in a closed loop.
\textbf{Source-Anchored Evidence Views} (S-AEV), inspired by virtual memory, stores retrieved documents in an external workspace and registers exposed passages using immutable, provenance-verified pointers.
As the active context fills, reversible context projection evicts bulky observations while retaining lightweight pointers, enabling exact on-demand recovery of earlier passages.
\textbf{Candidate-Scoped State Updates} (C-SSU), inspired by lexical scoping in programming languages, binds intermediate assessments, unresolved verification gaps, and reread intentions to the active candidate using S-AEV pointers.
Upon a candidate switch, a non-monotonic scoped reset clears stale assessments and citations before merging new observations, while validated reread coordinates are reinjected across context boundaries.

We evaluate \oursabbr{} against seven baselines across BrowseComp-Plus~\citep{bcp}, MuSiQue-Ans~\citep{musique}, and HotpotQA~\citep{hotpot} on DeepSeek-V4.1-Flash and Qwen3.8-27B.
Across all six benchmark--backbone settings, \oursabbr{} ranks first in both answer accuracy and evidence grounding, achieving gains of up to $32.99$ percentage points in BrowseComp-Plus accuracy and $20.35$ points in MuSiQue-Ans support F1 over the strongest baselines.
Controlled eviction and ablation studies further confirm reliable post-eviction evidence recovery under tight context budgets and zero stale-pointer leakage across candidate switches.

Our contributions are summarized as follows:
\begin{itemize}
\setlength{\itemsep}{2pt}
\setlength{\parsep}{0pt}
\setlength{\parskip}{0pt}

\item[\ding{182}] \textbf{\textit{Problem Formulation.}}
We characterize epistemic decoupling through evidence evaporation and hypothesis contamination, deriving three operational requirements for fidelity, isolation, and continuity.

\item[\ding{183}] \textbf{\textit{Method Design.}}
We introduce \oursabbr{}, a unified framework that anchors candidate-specific assessments to persistent evidence pointers, enabling grounded decision-making in long-horizon search.

\item[\ding{184}] \textbf{\textit{Experimental Validation.}}
We demonstrate consistent accuracy and grounding improvements across six benchmark--backbone settings and quantify the contributions of evidence recovery and hypothesis isolation through controlled experiments.

\end{itemize}

\section{Related Work}
\label{sec:related}
\begin{table*}[t]
    \centering
    \small
    \setlength{\tabcolsep}{10pt}
    \renewcommand{\arraystretch}{1.2}
\caption{
    \textbf{Comparison of representative methods across paradigms and capability categories.}
    \supportFull{} full support,
    \supportPartial{} partial support, and
    \supportNone{} no support.
    \emph{Source dereferencing}: actor rereads evicted passages on demand.
    \emph{Source workspace}: persistent actor-addressable original document store.
    \emph{Provenance span checks}: document version and exact substring validation.
    \emph{Compact projection}: bounded active context via compression or reversible eviction.
    \emph{Candidate isolation}: assessments and citations are scoped to the active candidate and purged upon hypothesis switches.
    \emph{Gap-to-pointer tethering}: unresolved verification gaps are linked to concrete next-read pointers.
}
\label{tab:mechanisms}

\resizebox{\textwidth}{!}{%
    \begin{tabular}{@{}lcccccc@{}}
        \toprule

        & \multicolumn{3}{c}{\textbf{I) Verbatim Fidelity \& Grounding}}
        & \multicolumn{3}{c}{\textbf{II) State Isolation \& Continuity}} \\
        \cmidrule(lr){2-4}
        \cmidrule(lr){5-7}

        \hspace{0.6em}\textbf{Method}
        & \textbf{\makecell{Source\\dereferencing}}
        & \textbf{\makecell{Source\\workspace}}
        & \textbf{\makecell{Provenance\\span checks}}
        & \textbf{\makecell{Compact\\projection}}
        & \textbf{\makecell{Candidate\\isolation}}
        & \textbf{\makecell{Gap-to-pointer\\tethering}} \\
        \midrule

        \addlinespace[0.3em]
        \multicolumn{7}{@{}l}{\textit{Linear reasoning-driven retrieval}} \\
        \addlinespace[0.1em]

        \hspace{1.5em}ReAct \textcolor{gray}{[ICLR23]}~\citep{react}
        & \supportNone
        & \supportPartial
        & \supportNone
        & \supportNone
        & \supportNone
        & \supportNone \\

        \hspace{1.5em}IRCoT \textcolor{gray}{[ACL23]}~\citep{ircot}
        & \supportPartial
        & \supportPartial
        & \supportNone
        & \supportNone
        & \supportNone
        & \supportNone \\

        \hspace{1.5em}Search-o1 \textcolor{gray}{[EMNLP25]}~\citep{search}
        & \supportPartial
        & \supportPartial
        & \supportPartial
        & \supportPartial
        & \supportNone
        & \supportNone \\

        \addlinespace[0.6em]
        \multicolumn{7}{@{}l}{\textit{Memory and context compression}} \\
        \addlinespace[0.1em]

        \hspace{1.5em}MemSearch-o1 \textcolor{gray}{[ACL26]}~\citep{memsearch}
        & \supportNone
        & \supportPartial
        & \supportNone
        & \supportFull
        & \supportPartial
        & \supportNone \\

        \hspace{1.5em}ACON \textcolor{gray}{[ICML26]}~\citep{acon}
        & \supportNone
        & \supportNone
        & \supportNone
        & \supportFull
        & \supportPartial
        & \supportPartial \\

        \addlinespace[0.6em]
        \multicolumn{7}{@{}l}{\textit{External corpus workspaces}} \\
        \addlinespace[0.1em]

        \hspace{1.5em}ReadAgent \textcolor{gray}{[ICML24]}~\citep{readagent}
        & \supportPartial
        & \supportFull
        & \supportNone
        & \supportFull
        & \supportNone
        & \supportNone \\

        \hspace{1.5em}DR-DCI \textcolor{gray}{[EMNLP26]}~\citep{drdci}
        & \supportFull
        & \supportFull
        & \supportPartial
        & \supportNone
        & \supportNone
        & \supportPartial \\

        \midrule
        \rowcolor{gray!12}
        \hspace{0.6em}\textbf{\oursabbr{} (Ours)}
        & \supportFull
        & \supportFull
        & \supportFull
        & \supportFull
        & \supportFull
        & \supportFull \\

        \bottomrule
    \end{tabular}%
}
\end{table*}

\paragraph{Linear Reasoning-Driven Retrieval.}
Search-augmented reasoning agents~\citep{flare,searchr1}, including ReAct~\citep{react}, IRCoT~\citep{ircot}, Search-o1~\citep{search}, and Self-RAG~\citep{selfrag}, tackle knowledge-intensive queries by interleaving chain-of-thought reasoning with iterative corpus retrieval.
In these systems, intermediate reasoning steps guide follow-up queries~\citep{selfask} while retrieved passages are filtered, distilled, or injected directly into the active trace.
However, without an explicit mechanism to scope and invalidate candidate-specific assessments and citations, stale judgments from rejected candidates can carry over across hypothesis shifts, violating candidate isolation and causing hypothesis contamination.

\paragraph{Memory and Context Compression.}
To sustain long-horizon execution within bounded context windows, memory-managed architectures~\citep{memorybank} such as MemGPT~\citep{memgpt}, MemSearch-o1~\citep{memsearch}, and ACON~\citep{acon} separate the active prompt from past observations by offloading, reorganizing, or summarizing interactions into compact memory states~\citep{recomp}.
Although these methods curb context growth and may retain archived entries for later recall, they manage evicted observations through lossy summaries or heuristic retrieval rather than immutable span handles.
As a result, they do not guarantee exact, provenance-verified recovery of evicted passages, leaving decision-critical qualifiers vulnerable to evidence evaporation.

\paragraph{External Corpus Workspaces.}
Rather than relying solely on in-place compression, workspace-centric approaches such as ReadAgent~\citep{readagent} and DR-DCI~\citep{drdci} retain raw source passages outside the active prompt for on-demand inspection.
By combining external document storage with interactive lookup, local workspace search, or selective workspace-preserving context resets, these methods preserve access to original text without overloading the active window.
Yet persistent storage alone separates archived evidence from ongoing verification progress.
Without a structured state linking unresolved verification gaps to concrete source locations, context resets can discard intermediate progress and leave acquired documents unconverted into grounded decisions.


\section{Preliminaries}
\label{sec:preliminaries}
\textbf{Long-Horizon Corpus Investigation.}\quad
We consider a long-horizon search task given an input query $q$ and a fixed document corpus $\mathcal{D}$.
At interaction step $t\in\{1,\dots,B\}$ under a shared request budget $B$, the agent pulls retrieved documents into a persistent local workspace $W_t\subseteq\mathcal{D}$ and records raw interaction blocks in an archived history $H_t$.
To distinguish currently visible evidence from evidence that remains recoverable after eviction, the controller maintains three complementary state objects.
The active evidence view $V_t$ contains verbatim passages visible in the current model request $C_t$, with $V_0=\varnothing$.
The persistent pointer registry $D_t$ stores lightweight source handles outside $C_t$.
The candidate-bound verification state $N_t$ records intermediate judgments and unresolved verification requirements linked to pointers in $D_t$.
Before dispatching step $t$, the controller augments $N_t$ with validated reread coordinates to form a tethered state block $\widetilde{N}_t$.
We formalize the exact representations and update rules for these state objects in \cref{sec:views,sec:notes}, and summarize all notation in \cref{tab:notations} in \cref{app:notation}.

\textbf{Problem Formulation.}\quad
Because the active request $C_t$ is constrained by the model context window $L$ with input tokens $I_t$, output reserve $O$, and safety margin $S$, the runtime controller projects the archive, prior active view, and tethered state into a bounded context before each actor step:
\begin{equation}
\begin{aligned}
C_t &= \Pi_{\mathrm{proj}}\!\left(q,\, H_t,\, V_{t-1},\, \widetilde{N}_t\right),\\
\text{s.t.}\quad & I_t(C_t)+O+S\le L \;\land\; t\le B,
\end{aligned}
\label{eq:prelim_proj}
\end{equation}
where $\Pi_{\mathrm{proj}}$ denotes the context projection and state-injection policy.
The controller then refreshes $V_t$ from the spans retained in $C_t$.
Conditioned on $C_t$, the actor selects its next search, source reread, state update, or terminal submission.
Upon termination at step $T\le B$, the investigation returns a final answer $\widehat{y}$ and a selected evidence support set $\widehat{G}$ from the cumulatively acquired workspace $R=W_T$.
Our objective is to maximize answer accuracy and evidence grounding under the shared request and context budgets.
Given reference answers $y^*$ and gold evidence annotations $G^*$, we evaluate semantic answer correctness using accuracy (Acc.) and evidence grounding using either evidence recall (E-Rec) over $R$ or document-level support F1 (S-F1) over $\widehat{G}$ as defined in \cref{app:judge}.

\section{Methodology}
\label{sec:method}
\begin{figure*}[!t]
    \centering
    \includegraphics[width=0.9\linewidth]{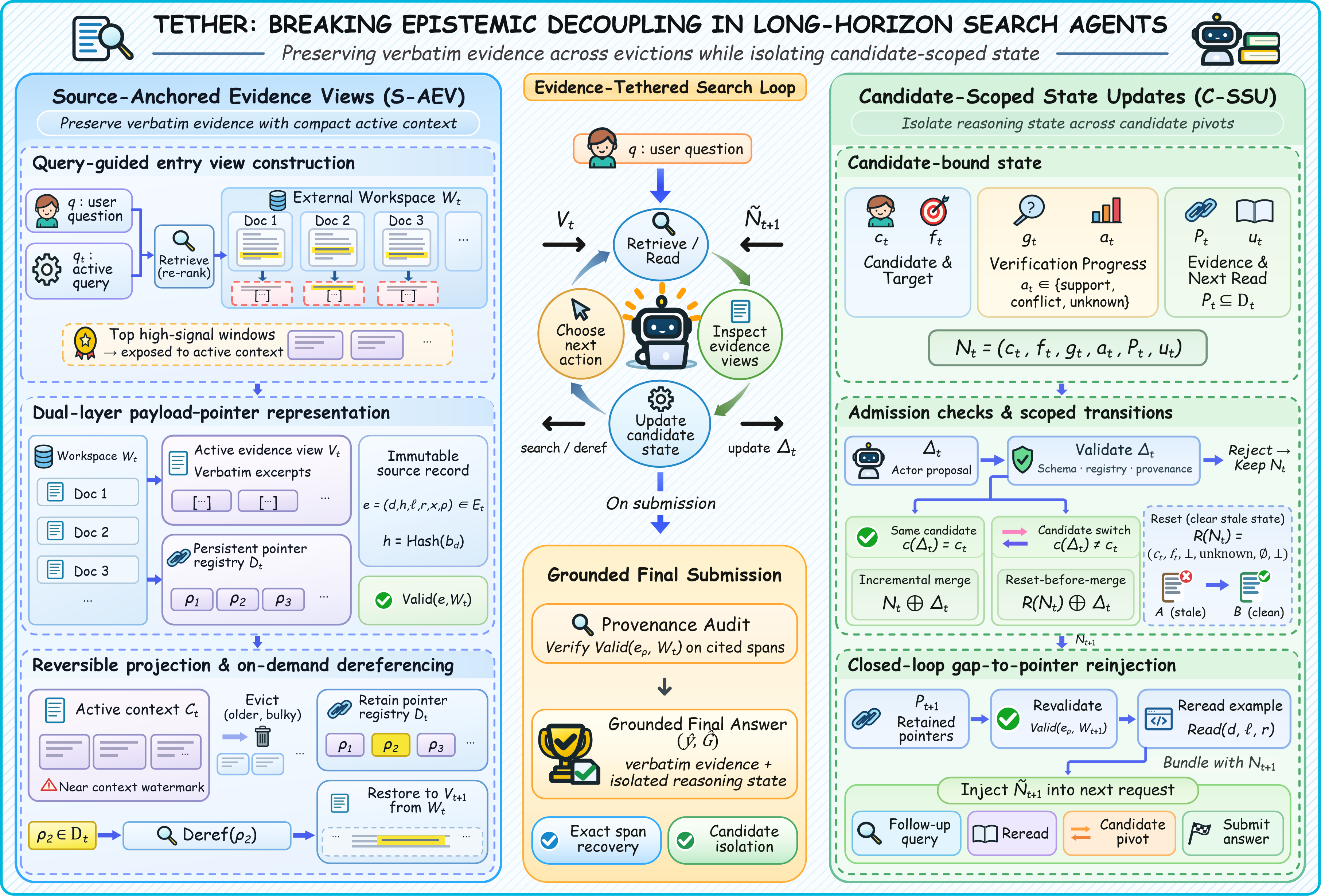}
    \vspace{-5pt}
    \caption{\textbf{Overview of \oursabbr{}.}
    \textit{Center:} The agent iteratively retrieves or rereads evidence, inspects active views, updates the candidate state, and decides whether to continue searching or submit a grounded answer with supporting source spans.
    \textit{Left:} S-AEV selects query-relevant passages for the active view $V_t$ and registers persistent source pointers in $D_t$, enabling exact recovery of evicted text from the external workspace $W_t$.
    \textit{Right:} C-SSU validates each proposed update, merges it into the current candidate state $N_t$, resets candidate-specific fields before merging upon a candidate switch, and passes verified reread coordinates into the next request.}
    \vspace{-10pt}
    \label{fig:workflow}
\end{figure*}

\subsection{Framework Overview}
\label{sec:overview}

During a long-horizon search, an agent can lose a decisive qualifier once an earlier passage leaves the active context, or carry judgments and citations from a rejected candidate into a new hypothesis.
As illustrated in \cref{fig:workflow}, \oursabbr{} addresses both failure modes by keeping source passages recoverable throughout the search while confining intermediate judgments to the active candidate.

The framework couples two modules in a closed loop.
First, S-AEV stores retrieved documents in an external workspace $W_t$, exposes compact query-relevant passages in the active evidence view $V_t$, and registers persistent pointers in $D_t$ so evicted passages can be reread verbatim.
Second, C-SSU maintains a candidate-bound verification state $N_t$ anchored to pointers $\mathcal{P}_t\subseteq D_t$, applies a scoped reset $\mathcal{R}$ to clear stale assessments and citations whenever the active candidate changes, and re-injects validated reread coordinates into subsequent requests.
Together, these modules preserve source accessibility across context evictions while selectively invalidating stale judgments upon candidate switches.
\Cref{alg:eci} formalizes the complete execution loop.

\subsection{S-AEV: Source-Anchored Evidence Views}
\label{sec:views}

\paragraph{Query-guided entry view construction.}
\label{sec:entry_views}
After retrieving many documents into the external workspace $W_t$, returning titles alone hides bridge entities buried in document bodies, whereas inserting full texts can quickly exhaust the active context $C_t$.
S-AEV resolves this tension by constructing compact, query-guided entry windows upon retrieval.
For each top-ranked candidate document in $W_t$, S-AEV selects the line with the highest lexical overlap with the question $q$ and active query $q_t$, extracts a bounded character window around that line, and retains the highest-scoring windows within a fixed token budget.
Exact scoring, tie-breaking, boundary offsets, and budget parameters are detailed in \cref{sec:app_method}.
Each retained span is registered as an immutable source record and attached to the retrieval receipt with its verbatim text, pointer $\rho$, and coordinates, making deep-ranked bridge clues available to the next active view without flooding the active context.

\paragraph{Dual-layer payload and pointer representation.}
\label{sec:payload_pointer}
Existing methods struggle to preserve exact source wording under bounded context windows because they tie active visibility to raw text retention: summarization can discard qualifiers and source identifiers, whereas retaining full documents can rapidly exhaust the context budget.
To break this coupling, S-AEV separates bulky verbatim text from lightweight, persistent reference handles.
Given an acquired document $d\in W_t$ with raw bytes $b_d$ and decoded text $T_d$, S-AEV registers every exposed passage in the span registry $\mathcal{E}_t$ as an immutable record:
\begin{equation}
\begin{aligned}
e &= (d, h, \ell, r, x, \rho) \in \mathcal{E}_t, \\
h &= \operatorname{Hash}(b_d), \quad x = T_d[\ell:r],
\end{aligned}
\label{eq:span}
\end{equation}
where $[\ell,r)$ is the character interval in $T_d$, $x$ is the verbatim substring payload, and $\rho$ is a reusable handle keyed by $(d,h,\ell,r)$.
To verify that every handle remains anchored to unaltered source text, S-AEV enforces a deterministic provenance predicate:
\begin{equation}
\begin{aligned}
\operatorname{Valid}(e,W_t)
  &\iff d\in W_t \land \operatorname{Hash}(b_d)=h \\
  &\quad {}\land 0\le\ell<r\le|T_d| \\
  &\quad {}\land T_d[\ell:r]=x.
\end{aligned}
\label{eq:valid_pred}
\end{equation}
This representation establishes a clean two-layer separation: the delivered pointer registry $D_t=\{\rho(e):e\in\mathcal{E}_t\}$ tracks all lightweight handles ever exposed, while the active evidence view $V_t\subseteq\mathcal{E}_t$ tracks only spans whose verbatim text currently resides in $C_t$.
Because the controller maintains $D_t$ outside the active context, previously exposed passages remain recoverable from $W_t$ without requiring their verbatim payloads to remain in $C_t$.

\paragraph{Reversible context projection and provenance-verified dereferencing.}
\label{sec:reversible_projection}
Over extended multi-round investigations, accumulating entry windows and follow-up reads eventually approaches the context limit.
Rather than summarizing old observations in place and permanently discarding their original wording, S-AEV performs reversible context projection coupled with on-demand pointer dereferencing.
When the interaction history exceeds the context watermark, S-AEV projects $H_t\to C_t$ by evicting complete older interaction blocks while leaving $D_t$ and $W_t$ intact.
Before dispatching $C_t$, the controller updates the active evidence view to reflect only spans physically present in the retained receipts:
\begin{equation}
\begin{aligned}
V_t = \bigl\{ e\in\mathcal{E}_t :\;
  & \operatorname{Valid}(e,W_t) \\
  & \land\; \operatorname{Present}(e,C_t) \bigr\},
\end{aligned}
\label{eq:active-view}
\end{equation}
where $\operatorname{Present}(e,C_t)$ checks whether payload $x$ appears in $C_t$.
Whenever later reasoning needs an evicted passage $\rho\in D_t\setminus\rho(V_t)$ or its surrounding lines, the actor dereferences $\rho$ against $W_t$ through the read and navigation actions detailed in \cref{sec:app_method}:
\begin{equation}
\begin{multlined}
\operatorname{Deref}(\rho,\Delta\ell,\Delta r)\\
{}=
\begin{cases}
(d,h,\ell',r',x',\rho'), & \text{if } \operatorname{Valid}(e_\rho,W_t), \\
\mathtt{BLOCKED}, & \text{otherwise},
\end{cases}
\end{multlined}
\label{eq:deref}
\end{equation}
for $\rho\in D_t$, where $[\ell',r')=[\ell-\Delta\ell,r+\Delta r)$ and $x'=T_d[\ell':r']$.
In particular, for every valid pointer $\rho\in D_t$, $\operatorname{Deref}(\rho,0,0)$ recovers the original verbatim payload even when $\rho\notin\rho(V_t)$.
By separating historical delivery $D_t$ from current visibility $V_t$, \cref{eq:deref} allows the agent to recover the original passage or its surrounding lines into $V_{t+1}$ through any valid pointer with deterministic provenance verification.

\subsection{C-SSU: Candidate-Scoped State Updates}
\label{sec:notes}

\paragraph{Candidate-bound structured state representation.}
\label{sec:state_tuple}
While S-AEV preserves verbatim access to source passages across context evictions, multi-candidate search further requires binding intermediate judgments to the active hypothesis.
Unscoped reasoning traces can conflate matching a candidate name with verifying the target attribute, allowing stale evidence to linger after a candidate is falsified.
To avoid this conflation, C-SSU consolidates reasoning into a compact candidate-bound state tuple:
\begin{equation}
\begin{aligned}
N_t &= (c_t,\, f_t,\, g_t,\, a_t,\, \mathcal{P}_t,\, u_t), \\
a_t &\in \{\mathrm{support},\mathrm{conflict},\mathrm{unknown}\}, \quad \mathcal{P}_t \subseteq D_t,
\end{aligned}
\label{eq:note}
\end{equation}
where $c_t$ is the active candidate entity, $f_t$ is the target attribute or relation requested by $q$, $g_t$ records the remaining verification gap, $a_t$ is the current assessment, $\mathcal{P}_t$ holds supporting S-AEV pointers, $u_t$ specifies the concrete next-read intention, and $\bot$ marks unset fields.
Separating $c_t$ from $f_t$ and $g_t$ makes unresolved verification requirements explicit, while anchoring $\mathcal{P}_t\subseteq D_t$ keeps those requirements tied to exact source coordinates across context evictions.

\paragraph{Non-monotonic scoped state transitions.}
\label{sec:scoped_reset}
A key failure mode in multi-step search is cross-candidate leakage during hypothesis pivots: when new evidence falsifies candidate $A$ and shifts focus to candidate $B$, residual judgments and citations from $A$ in monotonic memory can contaminate $B$.
C-SSU prevents automatic inheritance of candidate-specific state through a validated transition over actor-proposed partial updates $\Delta_t$.
Before applying $\Delta_t$, the controller checks schema validity and verifies that every cited pointer $\rho\in\mathcal{P}(\Delta_t)$ belongs to $D_t$ and passes provenance validation:
\begin{equation}
\begin{aligned}
&\operatorname{Adm}(\Delta_t) \iff \operatorname{SchemaOK}(\Delta_t) \\
&\quad {}\land \forall \rho\in\mathcal{P}(\Delta_t),\;
    \rho\in D_t \land \operatorname{Valid}(e_\rho,W_t).
\end{aligned}
\label{eq:note_adm}
\end{equation}
Here, $\operatorname{Adm}(\Delta_t)$ verifies source authenticity and pointer validity rather than semantic entailment, filtering out unverified handles before they can enter $N_t$.
To remove stale candidate-specific state whenever the candidate changes, C-SSU defines a non-monotonic scoped reset operator $\mathcal{R}$:
\begin{equation}
\mathcal{R}(N_t)
=
\bigl(c_t,\, f_t,\, \bot,\, \mathrm{unknown},\, \varnothing,\, \bot\bigr),
\label{eq:candidate-reset}
\end{equation}
which clears all candidate-specific fields $g_t,a_t,\mathcal{P}_t,u_t$ while preserving the question-level target $f_t$.
Letting $N\oplus\Delta$ denote partial field overwrite and $c(\Delta_t)$ denote the candidate specified in $\Delta_t$, which defaults to $c_t$ when omitted, C-SSU updates the state via:
\begin{equation}
\begin{multlined}
N_{t+1}=\\
\begin{cases}
\mathcal{R}(N_t)\oplus\Delta_t, & \text{if } \operatorname{Adm}(\Delta_t) \text{ and } c(\Delta_t)\ne c_t, \\
N_t\oplus\Delta_t, & \text{if } \operatorname{Adm}(\Delta_t) \text{ and } c(\Delta_t)=c_t, \\
N_t, & \text{otherwise}.
\end{cases}
\end{multlined}
\label{eq:candidate-update}
\end{equation}
On a candidate switch ($c(\Delta_t)\ne c_t$), $\mathcal{R}(N_t)\oplus\Delta_t$ clears the assessment, verification gap, citations, and next-read intention of the previous candidate before applying the new update.
For the same candidate ($c(\Delta_t)=c_t$), $N_t\oplus\Delta_t$ modifies only the fields specified in $\Delta_t$, preserving all remaining verification state.

\paragraph{Closed-loop gap-to-pointer re-injection.}
\label{sec:reinjection}
To maintain execution continuity across context projections, C-SSU closes the loop with S-AEV during request assembly.
For each retained pointer $\rho\in\mathcal{P}_{t+1}$, the controller re-checks $\operatorname{Valid}(e_\rho,W_{t+1})$ and resolves it into an executable read descriptor with exact document and span coordinates.
These live descriptors are bundled with $N_{t+1}$ into a tethered state block $\widetilde{N}_{t+1}$ and injected into the next request via $C_{t+1}=\Pi_{\mathrm{proj}}(q,H_{t+1},V_{t},\widetilde{N}_{t+1})$, which refreshes the active view to $V_{t+1}$ via \cref{eq:active-view}.
Conditioned on $\widetilde{N}_{t+1}$ and $V_{t+1}$, the actor can immediately execute the targeted reread $u_{t+1}$ to address $g_{t+1}$, issue a follow-up query, pivot cleanly via \cref{eq:candidate-update}, or submit a grounded final answer $(\widehat{y},\widehat{G})$ following \cref{app:answer-serialization}.
Consequently, even when the original evidence leaves the active context, the next request retains the unresolved verification gap, the current assessment, and validated coordinates for recovering relevant source passages.

\section{Experiments}
\label{sec:exp}
\begin{table*}[t]
\centering
\caption{\textbf{Main results on three retrieval-based question answering benchmarks.}
We report audited answer accuracy (Acc.) across all benchmarks, evidence recall (E-Rec) on BrowseComp-Plus, and document-level support F1 (S-F1) on MuSiQue-Ans and HotpotQA, with all scores in \%.
Within each backbone, the \textbf{best} and \underline{second-best} results are highlighted with \textbf{bold} and \underline{underline}, respectively.}
\vspace{-0.1em}
\label{tab:reduced}

\fontsize{8}{9.5}\selectfont
\setlength{\tabcolsep}{5pt}
\renewcommand{\arraystretch}{1.2}

\begin{tabularx}{\linewidth}{
    l||
    *{2}{>{\centering\arraybackslash}X}|
    *{2}{>{\centering\arraybackslash}X}|
    *{2}{>{\centering\arraybackslash}X}
}
\Xhline{1.2pt}
\rowcolor{CadetBlue!20}
\textbf{Methods}
& \multicolumn{2}{c|}{\textbf{BrowseComp-Plus}}
& \multicolumn{2}{c|}{\textbf{MuSiQue-Ans}}
& \multicolumn{2}{c}{\textbf{HotpotQA }} \\
\rowcolor{CadetBlue!20}
& Acc. $\uparrow$ & E-Rec $\uparrow$ & Acc. $\uparrow$ & S-F1 $\uparrow$ & Acc. $\uparrow$ & S-F1 $\uparrow$ \\
\Xhline{1.2pt}

\multicolumn{7}{l}{%
    \textcolor{gray}{\textit{backbone: deepseek-v4.1-flash}}%
} \\
\specialrule{0.8pt}{0pt}{0pt}
ReAct \textcolor{gray}{[ICLR23]}
& 26.80 & 25.69
& 36.08 & \underline{48.36}
& 57.79 & 49.67 \\
\rowcolor{gray!10}
IRCoT \textcolor{gray}{[ACL23]}
& 21.65 & 24.96
& 49.48 & 23.27
& 59.80 & 23.24 \\
ReadAgent \textcolor{gray}{[ICML24]}
& 14.43 & 7.82
& 29.90 & 28.40
& 56.28 & 31.30 \\
\rowcolor{gray!10}
Search-o1 \textcolor{gray}{[EMNLP25]}
& \underline{51.55} & 49.92
& 46.39 & 13.83
& 59.80 & 18.80 \\
MemSearch-o1 \textcolor{gray}{[ACL26]}
& 17.53 & 26.81
& 35.05 & 18.70
& 52.76 & 24.70 \\
\rowcolor{gray!10}
ACON \textcolor{gray}{[ICML26]}
& 49.48 & 48.87
& \underline{54.64} & 21.61
& 64.32 & 31.33 \\
DR-DCI \textcolor{gray}{[EMNLP26]}
& 41.24 & \underline{68.72}
& 41.24 & 41.04
& \underline{76.38} & \underline{76.41} \\
\specialrule{0.8pt}{0pt}{0pt}
\rowcolor{violet!6!gray!10}
\textbf{Ours}
& \textbf{84.54} & \textbf{78.40}
& \textbf{64.95} & \textbf{68.71}
& \textbf{81.41} & \textbf{76.46} \\
\specialrule{1.0pt}{0pt}{0pt}

\multicolumn{7}{l}{%
    \textcolor{gray}{\textit{backbone: qwen3.8-27b}}%
} \\
\specialrule{0.8pt}{0pt}{0pt}
ReAct \textcolor{gray}{[ICLR23]}
& 14.43 & 17.00
& 14.43 & 43.29
& 43.22 & 50.89 \\
\rowcolor{gray!10}
IRCoT \textcolor{gray}{[ACL23]}
& 26.80 & 34.30
& 43.30 & 40.01
& 56.28 & 57.08 \\
ReadAgent \textcolor{gray}{[ICML24]}
& 17.53 & 7.82
& 19.59 & 27.03
& 51.76 & 29.02 \\
\rowcolor{gray!10}
Search-o1 \textcolor{gray}{[EMNLP25]}
& 41.24 & 52.48
& 40.21 & \underline{55.16}
& 58.79 & 59.20 \\
MemSearch-o1 \textcolor{gray}{[ACL26]}
& 14.43 & 26.68
& \underline{50.52} & 51.80
& \underline{67.84} & 74.61 \\
\rowcolor{gray!10}
ACON \textcolor{gray}{[ICML26]}
& \underline{47.42} & 48.63
& 48.45 & 51.74
& 63.82 & \underline{76.03} \\
DR-DCI \textcolor{gray}{[EMNLP26]}
& 18.56 & \underline{63.83}
& 25.77 & 25.44
& 51.76 & 61.24 \\
\specialrule{0.8pt}{0pt}{0pt}
\rowcolor{violet!6!gray!10}
\textbf{Ours}
& \textbf{64.95} & \textbf{81.44}
& \textbf{57.73} & \textbf{67.58}
& \textbf{69.35} & \textbf{83.40} \\
\specialrule{1.0pt}{0pt}{0pt}

\end{tabularx}

\par\smallskip
\end{table*}

We evaluate the effectiveness, resilience, scalability, and internal design of \oursabbr{} through four questions.
\textbf{\hypertarget{ExpQ1}{Q1}} (Search Performance): How effectively does \oursabbr{} improve answer accuracy and evidence grounding over existing search paradigms across benchmarks and backbones?
\textbf{\hypertarget{ExpQ2}{Q2}} (Eviction Resilience): How resilient is \oursabbr{} to tightening context limits, and can it still recover critical evidence after earlier observations are evicted?
\textbf{\hypertarget{ExpQ3}{Q3}} (Corpus Scaling): How do answer accuracy and evidence recall behave as the retrieval pool expands to larger document scales?
\textbf{\hypertarget{ExpQ4}{Q4}} (Mechanism Attribution): How much does each core architectural choice in \oursabbr{} contribute to gains in answer accuracy, evidence discovery, and stability across hypothesis shifts?
We structure the following subsections around these questions.

\subsection{Experimental Setup}
\label{sec:setup}

\noindent\textbf{Datasets.}
We evaluate \oursabbr{} on BrowseComp-Plus~\citep{bcp} for multi-clue search over a fixed web corpus, MuSiQue-Ans~\citep{musique} for compositional reasoning over two to four hops, and HotpotQA~\citep{hotpot} for bridge and comparison questions in the fullwiki setting.
Detailed descriptions of the datasets and retrieval settings are provided in \cref{sec:datasets}.

\noindent\textbf{Baselines.}
We compare \oursabbr{} with seven representative baselines across three paradigms.
\textbf{(1) Linear reasoning-driven retrieval.}
ReAct \textcolor{gray}{[ICLR23]}~\citep{react}, IRCoT \textcolor{gray}{[ACL23]}~\citep{ircot}, and \mbox{Search-o1} \textcolor{gray}{[EMNLP25]}~\citep{search} interleave reasoning and retrieval within a single trajectory.
\textbf{(2) Memory and context compression.}
MemSearch-o1 \textcolor{gray}{[ACL26]}~\citep{memsearch} and ACON \textcolor{gray}{[ICML26]}~\citep{acon} reorganize or compress historical interactions to limit context growth.
\textbf{(3) External corpus workspaces.}
\mbox{ReadAgent} \textcolor{gray}{[ICML24]}~\citep{readagent} and DR-DCI \textcolor{gray}{[EMNLP26]}~\citep{drdci} maintain document stores for on-demand evidence access.
Detailed baseline descriptions are provided in \cref{sec:counterparts}.

\subsection{Search Performance}
\label{sec:results}
To address \textbf{\hyperlink{ExpQ1}{Q1}}, we compare Acc., E-Rec, and S-F1 against seven baselines across three benchmarks and two backbones in \cref{tab:reduced}.
\textbf{Obs. \ding{182}} \oursabbr{} ranks first in both answer accuracy and evidence grounding across every benchmark and backbone, uniformly outperforming all three baseline paradigms.
\textbf{Obs. \ding{183}} This advantage widens as search horizons lengthen and candidate ambiguity increases, reaching its largest margins on long-horizon BrowseComp-Plus.
\textbf{Obs. \ding{184}} By contrast, baselines split along opposite failure modes: compression agents such as ACON and ReadAgent lose provenance to evidence evaporation, whereas unscoped workspaces such as DR-DCI achieve broad recall yet falter in accuracy under hypothesis contamination.
\textbf{Obs. \ding{185}} This joint lead transfers cleanly across backbones, turning stronger reasoning models into wider accuracy gains while preserving top-ranked grounding on smaller models.

\begin{insightbox}
\textbf{Insight:}
\textbf{\oursabbr{} consistently improves both answer accuracy and evidence grounding over existing search paradigms across benchmarks and backbones, with its widest gains on long-horizon tasks.}
Tethering reversible verbatim views to candidate-scoped state breaks the trade-off between evidence evaporation and hypothesis contamination.
\end{insightbox}

\subsection{Eviction Resilience}
\label{sec:eviction}
\begin{figure}[t]
\centering
\includegraphics[width=\linewidth]{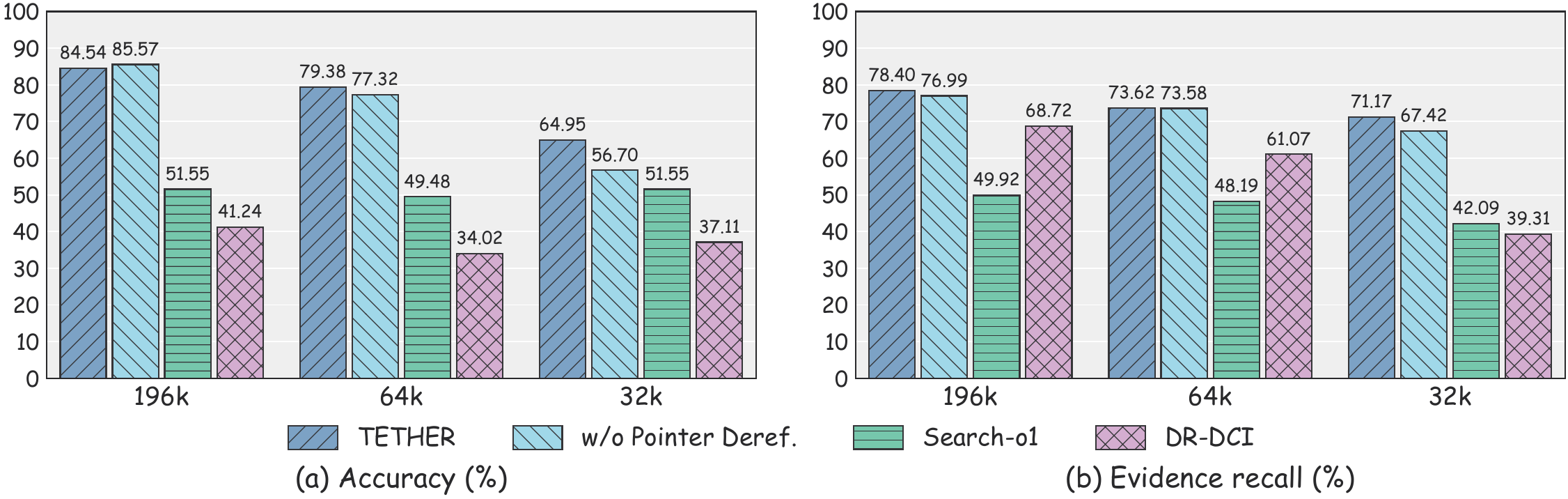}
\vspace{-1.5em}
\caption{
\small\textbf{Eviction resilience under tightening context limits.}
Panels (a) and (b) report answer accuracy and evidence recall on BrowseComp-Plus with DeepSeek-V4.1-Flash across context budgets of $196\text{k}$, $64\text{k}$, and $32\text{k}$ tokens, comparing \oursabbr{} against w/o Pointer Deref., Search-o1, and DR-DCI.
}
\label{fig:watermark}
\end{figure}

To address \textbf{\hyperlink{ExpQ2}{Q2}}, we tighten the context compaction watermark on BrowseComp-Plus with DeepSeek-V4.1-Flash from $196\text{k}$ to $64\text{k}$ and $32\text{k}$ tokens in \cref{fig:watermark}, comparing \oursabbr{} against w/o Pointer Deref.\ and the two strongest baselines from \cref{tab:reduced}, Search-o1 and DR-DCI.
\textbf{Obs. \ding{182}} \oursabbr{} sustains strong accuracy and high evidence recall across tightening budgets, leading all baselines in every regime; even under the tightest $32\text{k}$ limit, it surpasses every full-context baseline in \cref{tab:reduced} on both metrics.
\textbf{Obs. \ding{183}} Ablating pointer dereferencing confirms that post-eviction recovery underpins this resilience: as windows narrow and evictions intensify, \oursabbr{} steadily widens its lead over w/o Pointer Deref.\ in both accuracy and recall.
\textbf{Obs. \ding{184}} Competing paradigms, by contrast, break down under frequent eviction: DR-DCI suffers a sharp drop in recall while stalled at low accuracy, whereas Search-o1 remains capped at a low accuracy ceiling with declining recall.

\begin{insightbox}
\textbf{Insight:}
\textbf{\oursabbr{} remains highly resilient to tightening context limits and reliably recovers decision-critical evidence after eviction.}
Decoupling the persistent pointer registry $D_t$ from the active view $V_t$ turns eviction from irreversible \emph{evidence evaporation} into reversible, provenance-verified lookup whose value grows under tighter budgets.
\end{insightbox}

\subsection{Corpus Scaling}
\label{sec:corpus_scaling}
\begin{figure}[t]
\centering
\vspace{-0.8em}

\begin{subfigure}[t]{0.49\linewidth}
    \centering
    \includegraphics[width=\linewidth]{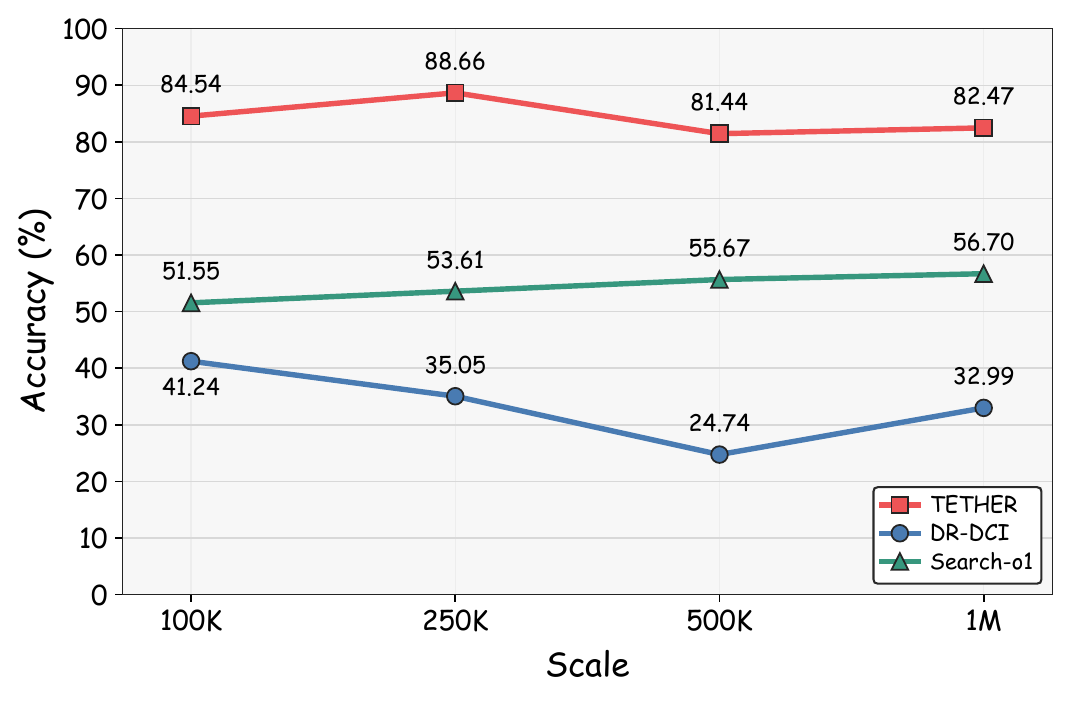}
    \caption{Answer accuracy}
    \label{fig:scaling_accuracy}
\end{subfigure}
\hfill
\begin{subfigure}[t]{0.49\linewidth}
    \centering
    \includegraphics[width=\linewidth]{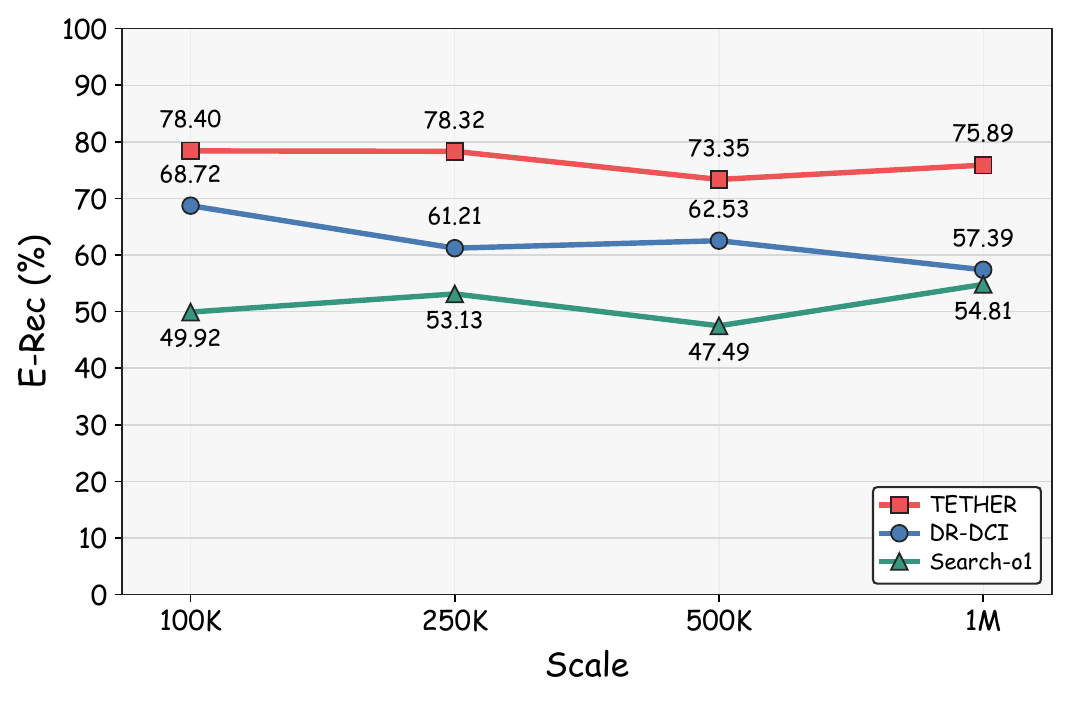}
    \caption{Evidence recall}
    \label{fig:scaling_evidence}
\end{subfigure}

\vspace{-0.5em}
\caption{
\small\textbf{Corpus scaling on BrowseComp-Plus.}
We progressively expand the retrieval corpus from
100K to 1M documents and report (a) answer accuracy
and (b) evidence recall.
}
\label{fig:corpus_scaling}
\vspace{-1.0em}
\end{figure}

To address \textbf{\hyperlink{ExpQ3}{Q3}}, we expand the BrowseComp-Plus retrieval pool tenfold from 100K to 1M documents on DeepSeek-V4.1-Flash and compare \oursabbr{} against the strongest linear-reasoning baseline Search-o1 and external-workspace baseline DR-DCI in \cref{fig:corpus_scaling}.
\textbf{Obs. \ding{182}} Across the tenfold expansion, \oursabbr{} consistently ranks first in both accuracy and recall, maintaining plateau-like stability with negligible net degradation even at 1M documents.
\textbf{Obs. \ding{183}} As deeper-rank distractors accumulate, DR-DCI's unscoped workspace suffers sharp declines in both recall and accuracy while preserving a wide recall--accuracy gap, allowing \oursabbr{} to widen its accuracy lead and nearly double its recall advantage at 1M documents.
\textbf{Obs. \ding{184}} Meanwhile, Search-o1's narrow snippet distillation avoids workspace flooding yet remains trapped at a low ceiling across all scales, leaving \oursabbr{} with an unbroken lead exceeding $25$ percentage points in accuracy and $20$ points in recall throughout.

\begin{insightbox}
\textbf{Insight:}
\textbf{\oursabbr{} sustains high accuracy and evidence recall with minimal degradation across a tenfold corpus expansion to 1M documents.}
Coupling query-guided verbatim entry windows with candidate-scoped state updates achieves deep coverage without distractor accumulation, overcoming both the degradation of unscoped workspaces and the low ceiling of narrow snippet distillation.
\end{insightbox}

\subsection{Mechanism Attribution}
\label{sec:ablation}
\begin{figure}[t]
\centering
\vspace{-0.8em}

\begin{subfigure}[t]{0.49\linewidth}
    \centering
    \includegraphics[width=\linewidth]{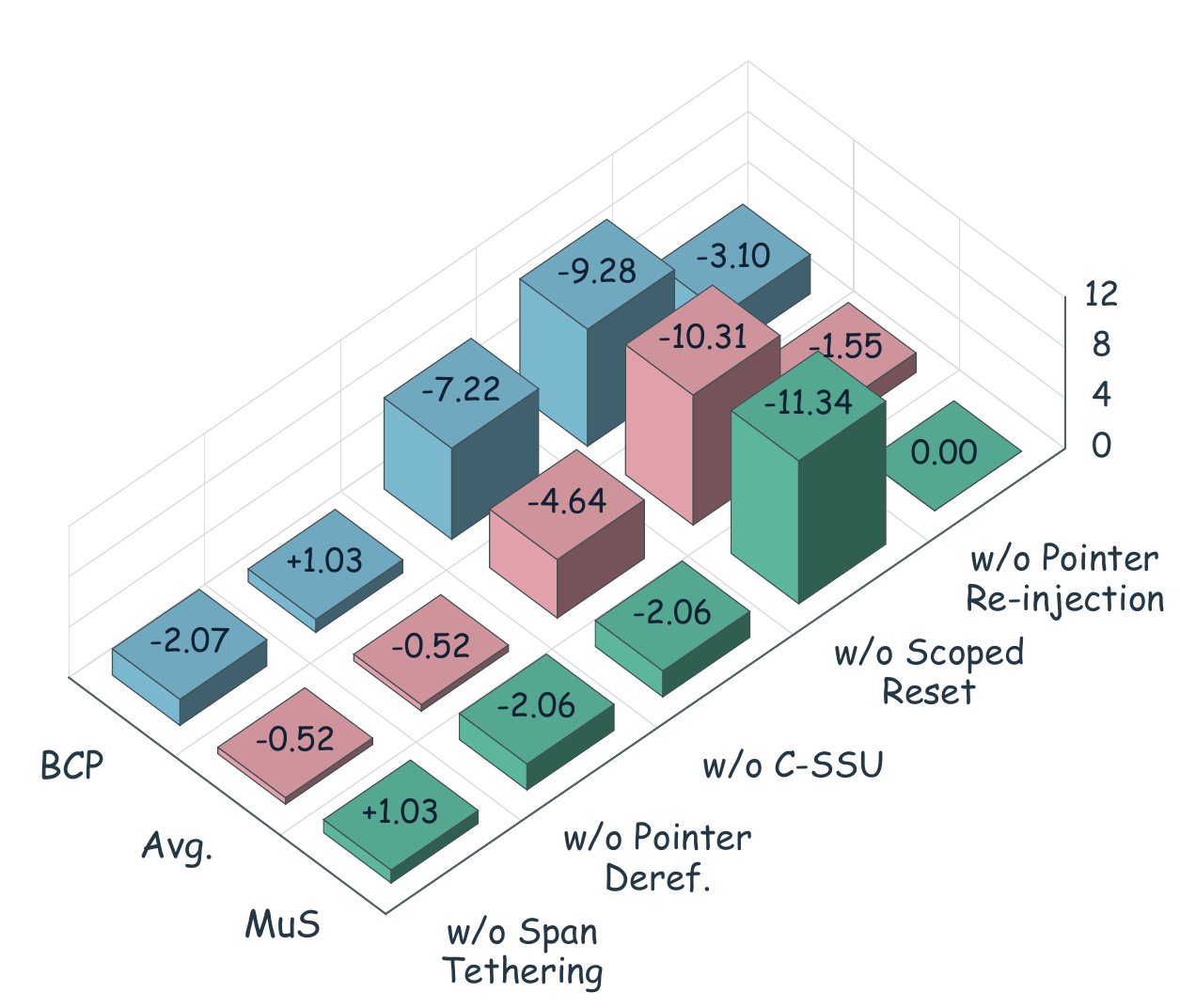}
    \caption{Answer accuracy}
    \label{fig:ablation_accuracy}
\end{subfigure}
\hfill
\begin{subfigure}[t]{0.49\linewidth}
    \centering
    \includegraphics[width=\linewidth]{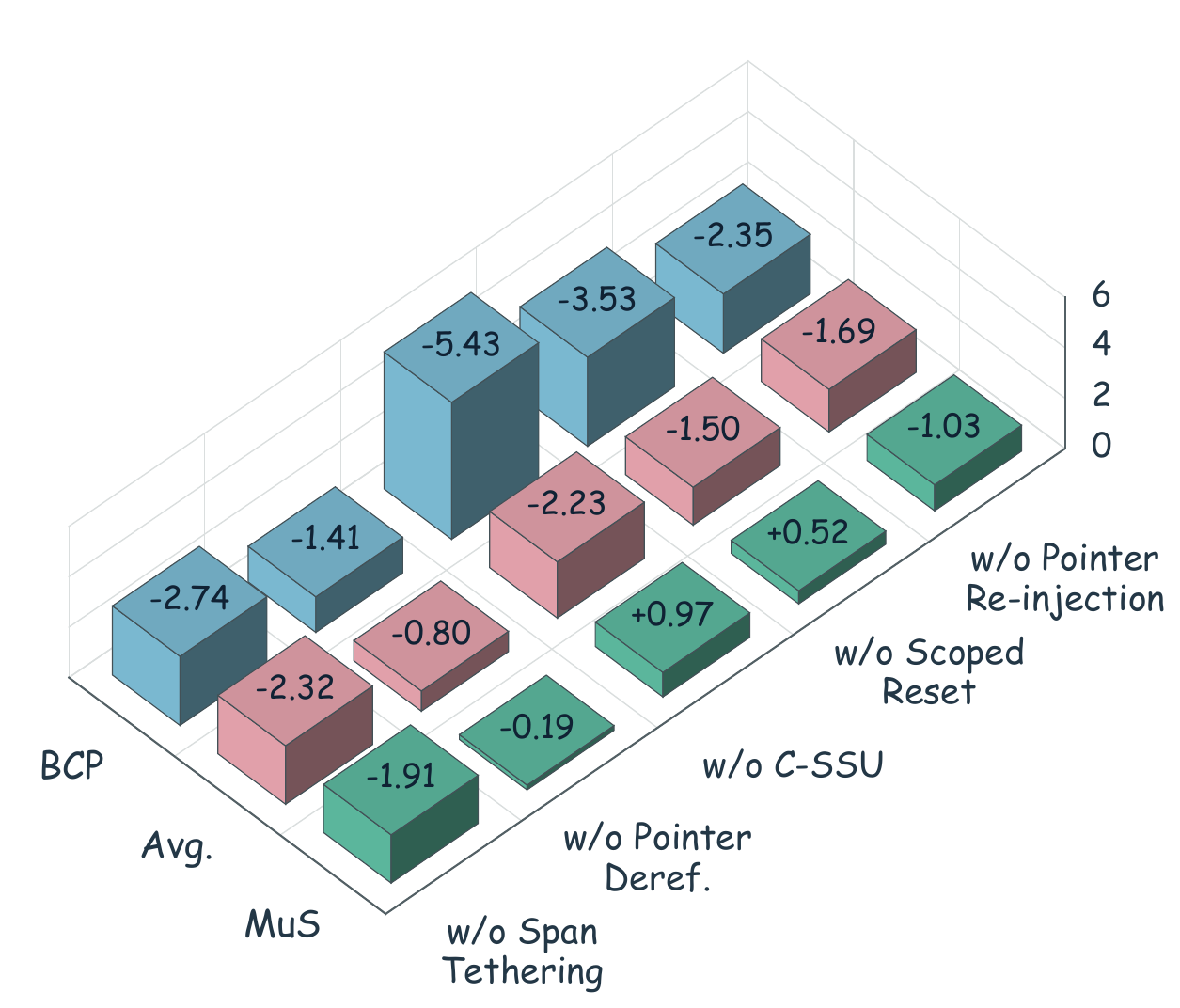}
    \caption{Evidence grounding}
    \label{fig:ablation_evidence}
\end{subfigure}

\par\smallskip
\begin{subfigure}[t]{\linewidth}
    \centering
    \includegraphics[width=\linewidth]{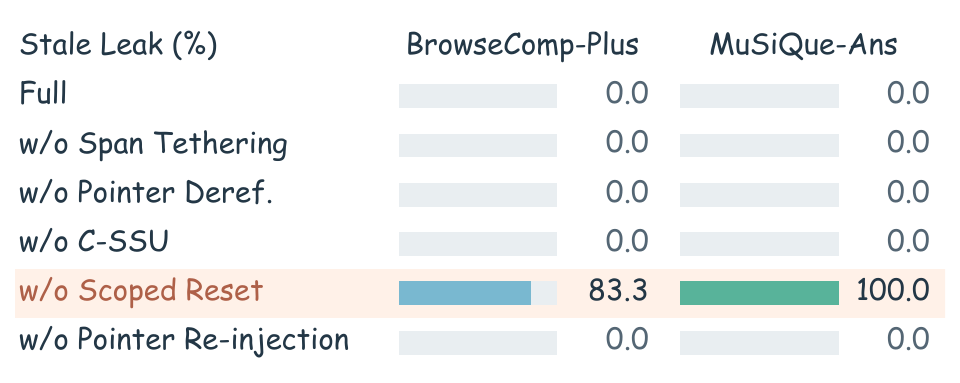}
    \caption{Stale-pointer leakage}
    \label{fig:ablation_leak}
\end{subfigure}

\vspace{-0.5em}
\caption{
\small\textbf{Component ablation of \oursabbr{}.}
In (a) and (b), bar heights encode absolute changes,
with signed labels reporting ablated scores minus Full
in percentage points.
Evidence scores correspond to E-Rec on BrowseComp-Plus
(BCP) and S-F1 on MuSiQue-Ans (MuS).
In (c), Stale Leak measures the fraction of candidate
switches retaining pointers from falsified candidates.
}
\label{fig:ablation}
\vspace{-1.0em}
\end{figure}

To address \textbf{\hyperlink{ExpQ4}{Q4}}, we ablate the core components of S-AEV and C-SSU across BrowseComp-Plus and MuSiQue-Ans under identical retrieval, sampling, and request budgets in \cref{fig:ablation}.
\textbf{Obs. \ding{182}} On the two-benchmark averages in panels (a) and (b), removing any component lowers both accuracy and grounding, making full \oursabbr{} the sole nondominated point in \cref{fig:ablation_pareto}.
\textbf{Obs. \ding{183}} Scoped reset $\mathcal{R}$ drives the largest accuracy drop: disabling it lowers average accuracy by over $10$ percentage points and raises stale-pointer leakage in (c) to $83.3\%$ on BrowseComp-Plus and $100.0\%$ on MuSiQue-Ans versus $0.0\%$ elsewhere, performing worse than removing C-SSU entirely.
\textbf{Obs. \ding{184}} On individual benchmarks, S-AEV and C-SSU act on complementary axes, with single-metric upticks always trading off the paired axis: relaxing source anchoring erodes evidence scores for occasional extra matches, whereas removing candidate scoping slightly lifts MuSiQue-Ans S-F1 at the expense of accuracy.

\begin{insightbox}
\textbf{Insight:}
\textbf{Source anchoring and candidate scoping jointly drive \oursabbr{}'s accuracy and grounding, achieving the best balanced trade-off.}
Relaxing either mechanism reintroduces epistemic unmooring, and retaining unscoped state without $\mathcal{R}$ degrades accuracy more than keeping no state.
\end{insightbox}

\section{Conclusion}
\label{sec:conclusion}
In this work, we identified epistemic decoupling---a disconnect between answer correctness and evidence grounding in long-horizon search agents---and traced it to two complementary failure modes: evidence evaporation under lossy compression and hypothesis contamination under unscoped accumulation.
To address both, we introduced \oursabbr{}, replacing pass-by-value summarization and flat accumulation with pass-by-reference evidence tethering and lexically scoped state management.
At the evidence layer, S-AEV makes context eviction reversible via persistent, provenance-verified pointers to source passages.
At the reasoning layer, C-SSU isolates candidate-specific judgments through scoped resets while maintaining verification continuity across context boundaries.
Across three benchmarks and two backbones, \oursabbr{} outperforms seven baselines in both answer accuracy and evidence grounding.
Together, these findings show that reliable long-horizon search requires preserving source access under bounded contexts while confining interpretation to the active hypothesis.



\bibliographystyle{icml2026}
\bibliography{sections/8_reference}

@inproceedings{bcp,
    title = "{B}rowse{C}omp-Plus: A Fair and Disentangled Evaluation Benchmark for Deep Search Agents",
    author = "Chen, Zijian  and
      Ma, Xueguang  and
      Zhuang, Shengyao  and
      Nie, Ping  and
      Zou, Kai  and
      Sharifymoghaddam, Sahel  and
      Liu, Andrew  and
      Green, Joshua  and
      Patel, Kshama  and
      Meng, Ruoxi  and
      Su, Mingyi  and
      Li, Yanxi  and
      Hong, Haoran  and
      Shi, Xinyu  and
      Liu, Xuye  and
      Oyarhoseini, Hosna  and
      Thakur, Nandan  and
      Zhang, Crystina  and
      Gao, Luyu  and
      Chen, Wenhu  and
      Lin, Jimmy",
    editor = "Liakata, Maria  and
      Moreira, Viviane P.  and
      Zhang, Jiajun  and
      Jurgens, David",
    booktitle = "Proceedings of the 64th Annual Meeting of the {A}ssociation for {C}omputational {L}inguistics (Volume 1: Long Papers)",
    month = jul,
    year = "2026",
    address = "San Diego, California, United States",
    publisher = "Association for Computational Linguistics",
    url = "https://aclanthology.org/2026.acl-long.1023/",
    doi = "10.18653/v1/2026.acl-long.1023",
    pages = "22349--22370",
    ISBN = "979-8-89176-390-6"
}

@inproceedings{flare,
  title={Active Retrieval Augmented Generation},
  author={Jiang, Zhengbao and Xu, Frank F. and Gao, Luyu and Sun, Zhiqing and Liu, Qian and Dwivedi-Yu, Jane and Yang, Yiming and Callan, Jamie and Neubig, Graham},
  booktitle={Proceedings of the 2023 Conference on Empirical Methods in Natural Language Processing (EMNLP)},
  year={2023}
}

@article{searchr1,
  title={Search-{R1}: Training {LLMs} to Reason and Leverage Search Engines with Reinforcement Learning},
  author={Jin, Bowen and Zeng, Hansi and Yue, Zhenrui and Yoon, Jinsung and Ar{\i}k, Sercan {\"O}. and Wang, Dong and Zamani, Hamed and Han, Jiawei},
  journal={arXiv preprint arXiv:2503.09516},
  year={2025}
}

@inproceedings{memorybank,
  title={MemoryBank: Enhancing Large Language Models with Long-Term Memory},
  author={Zhong, Wanjun and Guo, Lianghong and Gao, Qiqi and Ye, He and Wang, Yanlin},
  booktitle={Proceedings of the AAAI Conference on Artificial Intelligence (AAAI)},
  year={2024}
}

@inproceedings{selfask,
  title={Measuring and Narrowing the Compositionality Gap in Language Models},
  author={Press, Ofir and Zhang, Muru and Min, Sewon and Schmidt, Ludwig and Smith, Noah A. and Lewis, Mike},
  booktitle={Findings of the Association for Computational Linguistics: EMNLP 2023},
  year={2023}
}

@inproceedings{recomp,
  title={{RECOMP}: Improving Retrieval-Augmented {LMs} with Context Compression and Selective Augmentation},
  author={Xu, Fangyuan and Shi, Weijia and Choi, Eunsol},
  booktitle={International Conference on Learning Representations (ICLR)},
  year={2024}
}

@inproceedings{hotpot,
    title = "{H}otpot{QA}: A Dataset for Diverse, Explainable Multi-hop Question Answering",
    author = "Yang, Zhilin  and
      Qi, Peng  and
      Zhang, Saizheng  and
      Bengio, Yoshua  and
      Cohen, William  and
      Salakhutdinov, Ruslan  and
      Manning, Christopher D.",
    editor = "Riloff, Ellen  and
      Chiang, David  and
      Hockenmaier, Julia  and
      Tsujii, Jun{'}ichi",
    booktitle = "Proceedings of the 2018 Conference on Empirical Methods in Natural Language Processing",
    month = oct # "-" # nov,
    year = "2018",
    address = "Brussels, Belgium",
    publisher = "Association for Computational Linguistics",
    url = "https://aclanthology.org/D18-1259/",
    doi = "10.18653/v1/D18-1259",
    pages = "2369--2380"
}

@inproceedings{ircot,
    title = "Interleaving Retrieval with Chain-of-Thought Reasoning for Knowledge-Intensive Multi-Step Questions",
    author = "Trivedi, Harsh  and
      Balasubramanian, Niranjan  and
      Khot, Tushar  and
      Sabharwal, Ashish",
    editor = "Rogers, Anna  and
      Boyd-Graber, Jordan  and
      Okazaki, Naoaki",
    booktitle = "Proceedings of the 61st Annual Meeting of the {A}ssociation for {C}omputational {L}inguistics (Volume 1: Long Papers)",
    month = jul,
    year = "2023",
    address = "Toronto, Canada",
    publisher = "Association for Computational Linguistics",
    url = "https://aclanthology.org/2023.acl-long.557/",
    doi = "10.18653/v1/2023.acl-long.557",
    pages = "10014--10037"
}

@article{lostmiddle,
    title = "Lost in the Middle: How Language Models Use Long Contexts",
    author = "Liu, Nelson F.  and
      Lin, Kevin  and
      Hewitt, John  and
      Paranjape, Ashwin  and
      Bevilacqua, Michele  and
      Petroni, Fabio  and
      Liang, Percy",
    journal = "Transactions of the Association for Computational Linguistics",
    volume = "12",
    year = "2024",
    address = "Cambridge, MA",
    publisher = "MIT Press",
    url = "https://aclanthology.org/2024.tacl-1.9/",
    doi = "10.1162/tacl_a_00638",
    pages = "157--173"
}

@inproceedings{memsearch,
    title = "{M}em{S}earch-o1: Empowering Large Language Models with Reasoning-Aligned Memory Growth in Agentic Search",
    author = "Zhang, Sheng  and
      Li, Junyi  and
      Zhang, Yingyi  and
      Jia, Pengyue  and
      Wang, Yichao  and
      Qian, Xiaowei  and
      Zhang, Wenlin  and
      Wang, Maolin  and
      Liu, Yong  and
      Zhao, Xiangyu",
    editor = "Liakata, Maria  and
      Moreira, Viviane P.  and
      Zhang, Jiajun  and
      Jurgens, David",
    booktitle = "Proceedings of the 64th Annual Meeting of the {A}ssociation for {C}omputational {L}inguistics (Volume 1: Long Papers)",
    month = jul,
    year = "2026",
    address = "San Diego, California, United States",
    publisher = "Association for Computational Linguistics",
    url = "https://aclanthology.org/2026.acl-long.41/",
    doi = "10.18653/v1/2026.acl-long.41",
    pages = "925--943",
    ISBN = "979-8-89176-390-6"
}

@article{musique,
    title = "{M}u{S}i{Q}ue: Multihop Questions via Single-hop Question Composition",
    author = "Trivedi, Harsh  and
      Balasubramanian, Niranjan  and
      Khot, Tushar  and
      Sabharwal, Ashish",
    editor = "Roark, Brian  and
      Nenkova, Ani",
    journal = "Transactions of the Association for Computational Linguistics",
    volume = "10",
    year = "2022",
    address = "Cambridge, MA",
    publisher = "MIT Press",
    url = "https://aclanthology.org/2022.tacl-1.31/",
    doi = "10.1162/tacl_a_00475",
    pages = "539--554"
}

@inproceedings{search,
    title = "{S}earch-o1: Agentic Search-Enhanced Large Reasoning Models",
    author = "Li, Xiaoxi  and
      Dong, Guanting  and
      Jin, Jiajie  and
      Zhang, Yuyao  and
      Zhou, Yujia  and
      Zhu, Yutao  and
      Zhang, Peitian  and
      Dou, Zhicheng",
    editor = "Christodoulopoulos, Christos  and
      Chakraborty, Tanmoy  and
      Rose, Carolyn  and
      Peng, Violet",
    booktitle = "Proceedings of the 2025 Conference on Empirical Methods in Natural Language Processing",
    month = nov,
    year = "2025",
    address = "Suzhou, China",
    publisher = "Association for Computational Linguistics",
    url = "https://aclanthology.org/2025.emnlp-main.276/",
    doi = "10.18653/v1/2025.emnlp-main.276",
    pages = "5420--5438",
    ISBN = "979-8-89176-332-6"
}

@inproceedings{react,
 title={{ReAct}: Synergizing Reasoning and Acting in Language Models},
 author={Yao, Shunyu and Zhao, Jeffrey and Yu, Dian and Du, Nan and Shafran, Izhak and Narasimhan, Karthik and Cao, Yuan},
 booktitle={International Conference on Learning Representations}, year={2023}, url={https://arxiv.org/abs/2210.03629}}

@inproceedings{acon,
 title={{ACON}: Optimizing Context Compression for Long-horizon {LLM} Agents},
 author={Kang, Minki and Chen, Wei-Ning and Han, Dongge and Inan, Huseyin A and Wutschitz, Lukas and Chen, Yanzhi and Sim, Robert and Rajmohan, Saravan},
 booktitle={Proceedings of the 43rd International Conference on Machine Learning}, volume={306}, series={Proceedings of Machine Learning Research}, pages={55321--55375}, year={2026}, url={https://proceedings.mlr.press/v306/kang26b.html}}

@misc{drdci,
 title={{Dr-DCI}: Scaling Direct Corpus Interaction via Dynamic Workspace Expansion},
 author={Lu, Yi and Li, Zhuofeng and Nie, Ping and Zhang, Haoxiang and Zhang, Yuyu and Zou, Kai and Chen, Wenhu and Lin, Jimmy and Jiang, Dongfu and Zhang, Yu},
 year={2026}, eprint={2606.14885}, archivePrefix={arXiv}, note={Accepted to EMNLP 2026; cited preprint}, url={https://arxiv.org/abs/2606.14885}}

@inproceedings{selfrag,
 title={Self-{RAG}: Learning to Retrieve, Generate, and Critique through Self-Reflection},
 author={Asai, Akari and Wu, Zeqiu and Wang, Yizhong and Sil, Avirup and Hajishirzi, Hannaneh},
 booktitle={International Conference on Learning Representations}, year={2024}, url={https://openreview.net/forum?id=hSyW5go0v8}}

@inproceedings{sufficient,
 title={Sufficient Context: A New Lens on Retrieval Augmented Generation Systems},
 author={Joren, Hailey and Zhang, Jianyi and Ferng, Chun-Sung and Juan, Da-Cheng and Taly, Ankur and Rashtchian, Cyrus},
 booktitle={International Conference on Learning Representations}, year={2025}, url={https://proceedings.iclr.cc/paper_files/paper/2025/hash/33dffa2e3d2ab74a783d1a8c292f66d9-Abstract-Conference.html}}

@misc{memgpt,
 title={{MemGPT}: Towards {LLM}s as Operating Systems},
 author={Packer, Charles and Wooders, Sarah and Lin, Kevin and Fang, Vivian and Patil, Shishir G. and Stoica, Ion and Gonzalez, Joseph E.},
 year={2023}, eprint={2310.08560}, archivePrefix={arXiv}, url={https://arxiv.org/abs/2310.08560}}

@inproceedings{readagent,
 title={A Human-Inspired Reading Agent with Gist Memory of Very Long Contexts},
 author={Lee, Kuang-Huei and Chen, Xinyun and Furuta, Hiroki and Canny, John and Fischer, Ian},
 booktitle={Proceedings of the 41st International Conference on Machine Learning},
 volume={235},
 series={Proceedings of Machine Learning Research},
 pages={26396--26415},
 year={2024},
 publisher={PMLR},
 url={https://proceedings.mlr.press/v235/lee24c.html}}

\clearpage
\appendix
\onecolumn

\section{Notation}
\label{app:notation}
\Cref{tab:notations} summarizes the task, source-anchoring, candidate-scoping, budget, and evaluation notation.

\begin{table}[!ht]
\centering
\caption{\textbf{Notation and definitions.}}
\small
\renewcommand{\arraystretch}{1.12}
\begin{tabular}{p{0.36\linewidth}p{0.58\linewidth}}
\toprule
\textbf{Notation} & \textbf{Definition} \\
\midrule
$t$, $T$, $i$ & Interaction step index, terminal step, and evaluation-question index \\
\rowcolor{gray!10}
$q$, $q_t$, $\mathcal{D}$ & Input question, step-$t$ retrieval query, and fixed document corpus \\
$W_t$, $H_t$, $C_t$ & Persistent local workspace ($W_t\subseteq\mathcal{D}$), archived history, and active model request \\
\rowcolor{gray!10}
$\Pi_{\mathrm{proj}}$, $\lambda_{\mathrm{ev}}$ & Context projection/state-injection policy and evidence-grounding weight \\
$\widehat{y}$, $y^*$ & Final answer submitted by the agent and reference answer for the same question \\
\rowcolor{gray!10}
$\widehat{G}$, $G^*$, $R$ & Selected support, gold evidence, and final workspace documents ($R=W_T$) \\
$B$, $b$ & Shared model-request budget and remaining request budget \\
\rowcolor{gray!10}
$L$, $I_t$ & Model context window ceiling and active-request input token count \\
$O$, $S$ & Output token reserve and safety margin in context admission ($I_t+O+S\le L$) \\
\rowcolor{gray!10}
$\mathcal{E}_t$ & Span registry of exposed verbatim passages and immutable handles \\
$V_t$, $D_t$ & Active evidence view resident in $C_t$ and cumulative delivered pointer registry \\
\rowcolor{gray!10}
$d$, $b_d$, $T_d$ & Document identifier ($d\in W_t$), raw document bytes, and decoded text \\
$e=(d,h,\ell,r,x,\rho)$ & Immutable record in $\mathcal{E}_t$ linking a verbatim passage to its source and pointer \\
\rowcolor{gray!10}
$h$, $[\ell,r)$ & Document version digest $\operatorname{Hash}(b_d)$ and character interval in $T_d$ \\
$x$, $\rho$, $e_\rho$ & Verbatim text $T_d[\ell:r]$, its pointer $\rho$, and the span record indexed by $\rho$ \\
\rowcolor{gray!10}
$\mathcal{T}(q,q_t)$, $l_{d,m}$, $M_d$ & Filtered query lexical term set, $m$-th line of document $d$, and line count of $d$ \\
$m_d^*$, $o_d^*$ & Index of the top-scoring line and the character offset where it begins in $T_d$ \\
\rowcolor{gray!10}
$\delta_{\mathrm{pre}}$, $\delta_{\mathrm{post}}$ & Preceding and following character offsets around $o_d^*$ for entry window $[\ell_d,r_d)$ \\
$K_{\mathrm{cand}}$, $K_{\mathrm{win}}$, $B_{\mathrm{win}}$ & Document pool size, retained window limit, and total window token budget \\
\rowcolor{gray!10}
$\operatorname{Valid}(e,W_t)$, $\operatorname{Present}(e,C_t)$ & Checks for span provenance in $W_t$ and presence of the verbatim text in $C_t$ \\
$\operatorname{Deref}(\rho,\Delta\ell,\Delta r)$ & Provenance-checked lookup of $\rho$ over the expanded span $[\ell-\Delta\ell,r+\Delta r)$ \\
\rowcolor{gray!10}
$N_t=(c_t,f_t,g_t,a_t,\mathcal{P}_t,u_t)$ & Structured state that C-SSU maintains for the active candidate at step $t$ \\
$c_t$, $f_t$, $g_t$ & Active candidate, target attribute or relation, and remaining verification gap \\
\rowcolor{gray!10}
$a_t$, $\mathcal{P}_t$, $u_t$ & Evidence assessment for the active candidate (support, conflict, or unknown), the supporting pointer set $\mathcal{P}_t\subseteq D_t$, and the next planned read \\
$\Delta_t$, $\bot$ & Partial state update proposed by the actor and symbol for an unset field \\
\rowcolor{gray!10}
$c(\Delta_t)$, $\mathcal{P}(\Delta_t)$ & Candidate entity and cited pointer set specified in proposed update $\Delta_t$ \\
$\operatorname{Adm}(\Delta_t)$, $\operatorname{SchemaOK}(\Delta_t)$ & State-update admission predicate and schema-validity check \\
\rowcolor{gray!10}
$\mathcal{R}(N_t)$, $\oplus$, $\widetilde{N}_{t+1}$ & Candidate-scoped reset, partial field overwrite, and reinjected tethered state \\
$Q$, $A_i$, $J$ & Evaluation cohort, accepted answer aliases for question $i$, and semantic evaluator \\
\rowcolor{gray!10}
$R_i$, $G_i^{\mathrm{doc}}$ & Documents acquired for question $i$ and its gold evidence documents \\
$\widehat{G}_i$, $G_i^*$ & Predicted and gold supporting document sets for question $i$ \\
\rowcolor{gray!10}
Acc., E-Rec, S-F1 & Answer accuracy, evidence recall, and document support F1 \\
\bottomrule
\end{tabular}
\label{tab:notations}
\end{table}

\section{Experiment Details}
\label{app:experiment-details}
\label{app:config}

\subsection{Dataset Details}
\label{sec:datasets}
\label{app:cohorts}
\label{app:retrieval}
To comprehensively evaluate the effectiveness and generality of \oursabbr{}, we conduct experiments across three real-world search and multihop question-answering benchmarks that span diverse domains, investigation horizons, reasoning topologies, and retrieval paradigms: BrowseComp-Plus, MuSiQue-Ans, and HotpotQA.
Together, these benchmarks cover deeply constrained exploratory web search, tightly coupled multi-hop compositional reasoning, and explainable bridge and comparison synthesis over open-domain encyclopedic knowledge, under both dense semantic retrieval and lexical BM25 retrieval backends.
Table~\ref{tab:statistic} summarizes their complementary characteristics. Detailed descriptions follow:

\begin{itemize}[leftmargin=*,nosep]
  \item \textbf{BrowseComp-Plus~\citep{bcp}.} A deeply constrained, multi-clue web search benchmark designed for fair and disentangled evaluation of deep search agents over fixed web corpora with dense retrieval (\tool{Qwen/Qwen3-Embedding-4B}). Each query combines multiple interdependent entity constraints and indirect clues scattered across heterogeneous web pages, requiring sustained exploratory search, cross-document verification, and iterative candidate falsification rather than single-pass lookup. Its long-horizon, high-distractor nature directly stress-tests an agent's ability to maintain verbatim evidence fidelity and prevent hypothesis contamination across extended search trajectories.

  \item \textbf{MuSiQue-Ans~\citep{musique}.} A multi-step compositional question-answering benchmark built around tightly coupled reasoning chains spanning two to four hops over encyclopedic paragraphs with lexical BM25 retrieval. Unlike shallow multihop benchmarks susceptible to reasoning shortcuts, MuSiQue-Ans enforces genuine sequential dependency across intermediate sub-questions, where later retrieval steps depend critically on accurately resolving earlier entity bridges. This benchmark evaluates whether an agent can preserve intermediate evidence and sustain coherent multi-hop inference without losing provenance across hops.

  \item \textbf{HotpotQA~\citep{hotpot}.} A diverse, explainable multihop question-answering benchmark over open-domain Wikipedia articles under the fullwiki setting with lexical BM25 retrieval, encompassing both bridge reasoning (linking entities through intermediate documents) and comparison reasoning (contrasting properties across distinct entities). Beyond final answer correctness, HotpotQA provides document-level supporting-fact annotations, challenging agents to jointly deliver accurate answers and verifiable provenance across open-domain encyclopedic text.
\end{itemize}

\begin{table}[h]
\centering
\vspace{5pt}
\caption{\textbf{Overview} of benchmarks used in experiments, highlighting their complementary domains, reasoning challenges, retrieval modes, and grounding metrics.}
\resizebox{\linewidth}{!}{%
\begin{tabular}{l||cccc}
\hline\thickhline
\rowcolor{lightgray}
\textbf{Dataset} & \textbf{Domain \& Corpus} & \textbf{Core Challenge} & \textbf{Retrieval Mode} & \textbf{Grounding Metric} \\
\hline
BrowseComp-Plus & Open Web Pages & Deep Multi-Clue Search \& Falsification & Dense (\tool{Qwen3-Emb-4B}) & Document E-Rec \\
MuSiQue-Ans & Encyclopedic Passages & 2--4 Hop Compositional Chaining & Lexical (FTS5 BM25) & Document S-F1 \\
HotpotQA & Full-Wiki Articles & Bridge \& Comparison Synthesis & Lexical (FTS5 BM25) & Document S-F1 \\
\hline
\end{tabular}%
}
\vspace{-5pt}
\label{tab:statistic}
\end{table}

\subsection{Counterpart Details}
\label{sec:counterparts}
This section presents a detailed overview of the seven baseline methods employed in our experiments. All baselines are adapted from their official repositories to the shared corpus retrieval backends under a $16{,}384$-token per-request output cap and a $300$-request (or $300$-turn) execution ceiling.
\begin{itemize}[leftmargin=*,nosep]
  \item \textbf{ReAct}~\textcolor{gray}{[ICLR'23]}~\citep{react}. A foundational agentic framework that synergizes free-form chain-of-thought reasoning with discrete environment actions in a single interleaved conversation loop. In our shared-corpus adaptation, ReAct alternates reasoning traces with search and document-lookup actions over its active context, testing linear reasoning-driven retrieval without dedicated memory compression or external workspace management.

  \item \textbf{IRCoT}~\textcolor{gray}{[ACL'23]}~\citep{ircot}. An iterative retrieval-augmented reasoning method that interleaves step-by-step chain-of-thought generation with corpus retrieval. Each generated reasoning sentence informs the next search query over the shared backend, progressively accumulating retrieved paragraphs into the prompt to guide multi-step deduction on knowledge-intensive questions.

  \item \textbf{Search-o1}~\textcolor{gray}{[EMNLP'25]}~\citep{search}. An agentic search-enhanced reasoning framework that augments large reasoning models with an internal document-reasoning module. Rather than appending raw retrieved passages directly into the main reasoning trace, Search-o1 refines and distills retrieved documents through an internal reasoning stage before injecting concise findings back into the active trajectory.

  \item \textbf{MemSearch-o1}~\textcolor{gray}{[ACL'26]}~\citep{memsearch}. A memory-augmented agentic search framework that organizes historical search interactions into an entity--action--time memory graph for reasoning-aligned memory growth. After shared first-stage corpus retrieval, MemSearch-o1 applies its internal \tool{BAAI/bge-small-en-v1.5} encoder for downstream memory selection, with all helper-model calls counted against the shared $300$-request budget.

  \item \textbf{ACON}~\textcolor{gray}{[ICML'26]}~\citep{acon}. A prompt-optimized context compression framework designed for long-horizon LLM agents. ACON pairs a Python-action execution interface with a frozen compression prompt---selected on development trajectories disjoint from our evaluation cohorts---that condenses lengthy interaction histories into structured summaries and pending task lists to keep active context within token limits.

  \item \textbf{ReadAgent}~\textcolor{gray}{[ICML'24]}~\citep{readagent}. A human-inspired reading agent designed to process very long contexts through episode pagination, gist memory, and interactive look-up. ReadAgent segments retrieved documents into discrete pages, condenses each page into a concise gist memory to maintain global coverage within bounded context limits, and selectively revisits original pages on demand when fine-grained details are needed to resolve a query.

  \item \textbf{DR-DCI}~\textcolor{gray}{[EMNLP'26]}~\citep{drdci}. A direct corpus interaction framework that scales long-horizon search through dynamic external workspace expansion. Using its official workspace implementation, DR-DCI materializes $300$ to $600$ top-ranked documents per pull into a persistent local filesystem workspace and equips the agent with \tool{read}, \tool{shell}, and \tool{pull} actions alongside periodic conversation resets.
\end{itemize}

\subsection{Evaluation Protocol}
\label{app:judge}
To jointly assess end-to-end decision quality and evidence grounding, we evaluate all methods using three complementary metrics: Answer Accuracy (\textbf{Acc.}), Evidence Recall (\textbf{E-Rec}), and Document Support F1 (\textbf{S-F1}).

\paragraph{Answer Accuracy (Acc.).}
For an evaluation set $Q$, answer accuracy measures the percentage of questions whose submitted answer $\widehat{y}_i$ semantically matches the reference answer $y_i^*$ or its accepted aliases $A_i$ under a reference-based semantic evaluator $J$:
\begin{equation}
 \operatorname{Acc}(Q)=\frac{100}{|Q|}\sum_{i\in Q}\mathbf{1}\!\left[J(q_i,\widehat{y}_i,y_i^*,A_i)=\mathrm{correct}\right],
\end{equation}
where all non-correct outcomes (including missing, invalid, or abstained responses) remain in the denominator $|Q|$.
Acc.\ directly characterizes an agent's end-to-end reasoning and decision reliability, reflecting whether multi-step exploration and candidate verification successfully converge to a correct final answer rather than stalling or committing to a false hypothesis.

\paragraph{Evidence Recall (E-Rec).}
On BrowseComp-Plus, let $G_i^{\mathrm{doc}}$ denote the set of gold annotated evidence documents for question $i$, and let $R_i$ denote the set of all distinct documents acquired in the agent's workspace during trajectory $i$.
Evidence recall is defined as the macro-averaged fraction of gold documents discovered:
\begin{equation}
 \operatorname{E-Rec}(Q)=\frac{100}{|Q|}\sum_{i\in Q}\frac{|R_i\cap G_i^{\mathrm{doc}}|}{|G_i^{\mathrm{doc}}|}.
\end{equation}
E-Rec characterizes an agent's search coverage and information-acquisition completeness over long horizons, distinguishing failures caused by insufficient exploration from failures caused by losing or misinterpreting already-retrieved evidence.

\paragraph{Document Support F1 (S-F1).}
On MuSiQue-Ans and HotpotQA, let $\widehat{G}_i$ and $G_i^*$ denote the predicted and gold sets of supporting documents for question $i$.
Document-level support F1 computes the macro-averaged harmonic mean of precision and recall between $\widehat{G}_i$ and $G_i^*$:
\begin{equation}
 \operatorname{S-F1}(Q)=\frac{100}{|Q|}\sum_{i\in Q}\frac{2|\widehat{G}_i\cap G_i^*|}{|\widehat{G}_i|+|G_i^*|}.
\end{equation}
S-F1 characterizes the precision and fidelity of evidence attribution: high S-F1 requires the agent not only to locate all necessary supporting documents (high recall), but also to cite them accurately without omitting key sources or introducing spurious, ungrounded citations (high precision).

\section{Additional Experiments}
\label{app:additional-experiments}

\subsection{Pareto-Frontier Analysis of Accuracy and Evidence Grounding}
\label{app:pareto}
\begin{figure}[t]
\centering
\vspace{-0.8em}

\includegraphics[width=\linewidth]{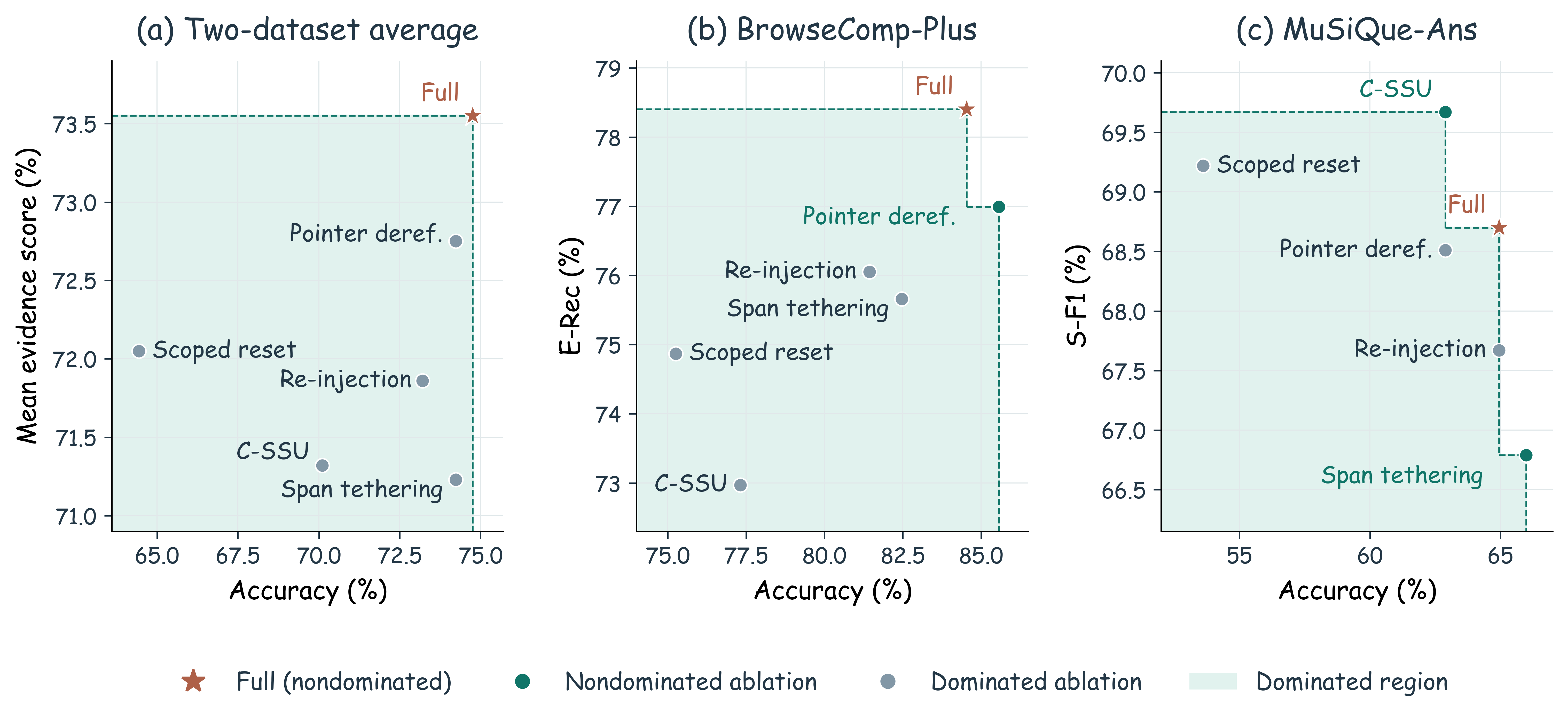}

\vspace{-0.5em}
\caption{
\small\textbf{Empirical Pareto frontiers of answer accuracy
and evidence grounding.}
Full \oursabbr{} strictly dominates all evaluated ablations
on the two-benchmark averages (a) and remains nondominated
on both BrowseComp-Plus (b) and MuSiQue-Ans (c).
Each point represents an evaluated configuration, with
labels identifying the removed components.
Higher values are preferred along both axes.
Shaded regions indicate the weakly dominated objective
space, with dashed lines marking its boundary.
}
\label{fig:ablation_pareto}
\vspace{-1.0em}
\end{figure}

To examine how each architectural component shapes the joint trade-off between decision accuracy and verifiable evidence grounding, \cref{fig:ablation_pareto} plots the empirical Pareto frontiers across all evaluated configurations on BrowseComp-Plus, MuSiQue-Ans, and their two-benchmark average.
\textbf{Obs. \ding{182}} On the two-dataset average in panel (a), full \oursabbr{} occupies the upper-right corner as the sole nondominated point, strictly dominating every ablated configuration across both accuracy and mean evidence score.
\textbf{Obs. \ding{183}} The geometric displacement of dominated points in panel (a) exposes an orthogonal division of labor: removing candidate-scoping mechanisms such as Scoped reset and C-SSU shifts configurations sharply leftward along the accuracy axis, whereas removing source anchoring in Span tethering pulls performance sharply downward along the evidence axis, with Re-injection and Pointer deref.\ receding along both dimensions.
\textbf{Obs. \ding{184}} On individual benchmarks, full \oursabbr{} remains nondominated throughout, strictly dominating four of the five ablations while attaining the highest evidence recall on BrowseComp-Plus in panel (b), and anchoring the central knee of the frontier on MuSiQue-Ans in panel (c).
\textbf{Obs. \ding{185}} Across panels (b) and (c), the few remaining nondominated ablations lie at unbalanced extremes where a marginal uptick on one axis consistently triggers a clear retreat on the paired axis, confirming that no reduced configuration matches the joint performance of full \oursabbr{}.

\begin{insightbox}
\textbf{Insight:}
\textbf{Full \oursabbr{} is the unique configuration that achieves strict Pareto dominance on the two-benchmark average while remaining nondominated on every individual benchmark.}
The orthogonal displacement patterns across panels confirm that source anchoring and candidate scoping jointly contribute to the balanced operating point of \oursabbr{}, providing complementary benefits that prevent the agent from sliding into one-sided accuracy or provenance losses.
\end{insightbox}

\subsection{Cross-Backbone Rank Stability and Scaling}
\label{app:backbone_stability}
\begin{figure*}[t]
\centering
\vspace{-0.8em}

\begin{subfigure}[t]{0.32\linewidth}
    \centering
    \includegraphics[width=\linewidth]{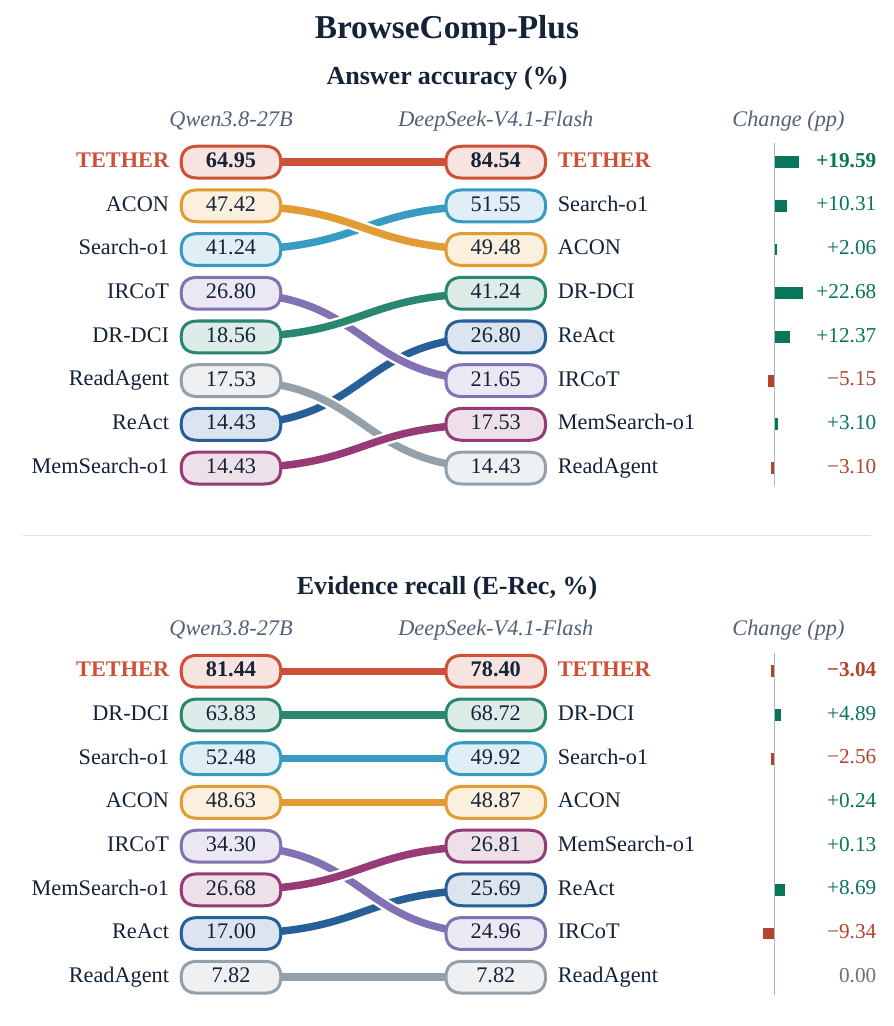}
    \caption{BrowseComp-Plus}
    \label{fig:backbone_bcp}
\end{subfigure}
\hfill
\begin{subfigure}[t]{0.32\linewidth}
    \centering
    \includegraphics[width=\linewidth]{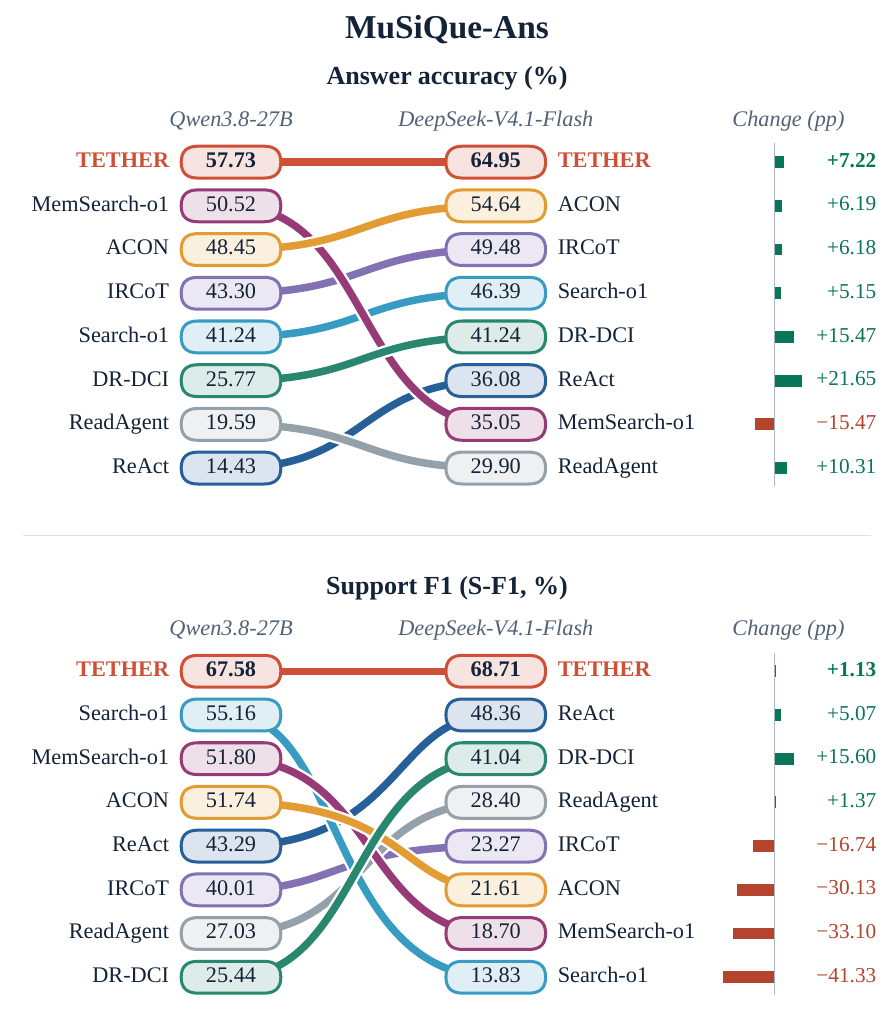}
    \caption{MuSiQue-Ans}
    \label{fig:backbone_musique}
\end{subfigure}
\hfill
\begin{subfigure}[t]{0.32\linewidth}
    \centering
    \includegraphics[width=\linewidth]{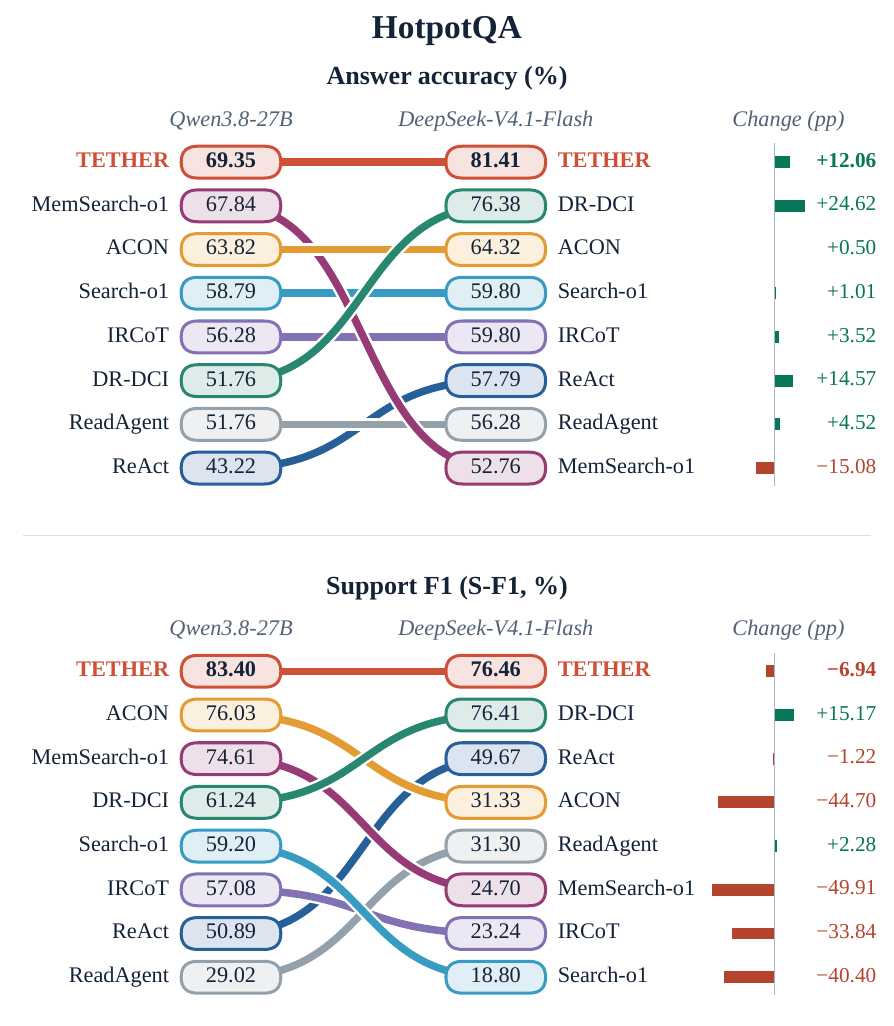}
    \caption{HotpotQA}
    \label{fig:backbone_hotpot}
\end{subfigure}

\vspace{-0.5em}
\caption{
\small\textbf{Cross-backbone rank and score transitions from Qwen3.8-27B to DeepSeek-V4.1-Flash.}
Panels (a), (b), and (c) show rank trajectories and percentage-point shifts on BrowseComp-Plus, MuSiQue-Ans, and HotpotQA for answer accuracy (top) and evidence grounding (bottom: E-Rec on BrowseComp-Plus and S-F1 on MuSiQue-Ans and HotpotQA).
\oursabbr{} holds an unbroken first-place rank in every panel across both backbones, while competing baselines exhibit substantial rank churn and provenance collapse.
For an in-depth study, see \cref{sec:results,app:backbone_stability}.
}
\label{fig:backbone_stability}
\vspace{-1.0em}
\end{figure*}

To examine whether the advantages of \oursabbr{} generalize reliably across backbone model families, \cref{fig:backbone_stability} tracks method rankings and score shifts from Qwen3.8-27B to DeepSeek-V4.1-Flash across all three benchmarks.
\textbf{Obs. \ding{182}} Across all six accuracy and evidence panels spanning BrowseComp-Plus in (a), MuSiQue-Ans in (b), and HotpotQA in (c), \oursabbr{} is the sole method that maintains an unbroken first-place ranking on both backbones, whereas every competing baseline undergoes frequent rank crossings beneath it.
\textbf{Obs. \ding{183}} Upgrading from Qwen3.8-27B to DeepSeek-V4.1-Flash yields consistent accuracy scaling for \oursabbr{} on every benchmark, led by nearly twenty percentage points on BrowseComp-Plus and double-digit gains on HotpotQA, whereas competing paradigms exhibit erratic cross-backbone transfer such as sharp multihop regressions in MemSearch-o1 and near stagnation in ACON.
\textbf{Obs. \ding{184}} The contrast is most pronounced in evidence grounding on MuSiQue-Ans and HotpotQA, where compression and linear-reasoning baselines including ACON, MemSearch-o1, Search-o1, and IRCoT suffer severe S-F1 collapses of thirty to fifty percentage points under DeepSeek-V4.1-Flash as stronger parametric reasoning detaches answers from explicit sources, while \oursabbr{} preserves top-ranked grounding on both backbones.

\begin{insightbox}
\textbf{Insight:}
\textbf{\oursabbr{} achieves unbroken first-place rankings and backbone-agnostic provenance stability across model families, consistently translating stronger reasoning backbones into higher accuracy without sacrificing evidence grounding.}
Because verbatim source handles and candidate-scoped state enforce grounding structurally rather than relying on backbone-specific prompting habits, \oursabbr{} avoids the severe rank churn and citation collapse observed across baseline paradigms.
\end{insightbox}

\section{Algorithm}
\label{app:algorithms}

\cref{alg:eci} formalizes the closed-loop inference workflow of \oursabbr{}, illustrating how \oneabbr{} and \twoabbr{} interoperate under the shared request budget $B$ and context ceiling $L$.

\begingroup
\ifcsname algorithm2e\endcsname\else
  \newenvironment{algorithm2e}[1][htbp]
    {\begin{algorithm}[#1]}
    {\end{algorithm}}
\fi

\SetAlgoVlined
\DontPrintSemicolon
\LinesNumbered
\SetAlFnt{\small}
\SetAlgoNlRelativeSize{-1}
\SetNlSty{textnormal}{\color{gray}}{}
\setlength{\algomargin}{1.8em}

\definecolor{tetheralgorithmblue}{RGB}{72,110,140}
\newcommand{\componenttag}[1]{\textcolor{tetheralgorithmblue}{\footnotesize\textbf{#1}}}
\SetCommentSty{componenttag}
\SetKwComment{tcp}{$\triangleright$ }{}

\begin{algorithm2e}[H]
\caption{Evidence-Tethered Inference with \oursabbr{}}
\label{alg:eci}
\label{app:answer-serialization}

\KwIn{Question $q$, corpus $\mathcal{D}$, shared request budget $B$, input limit $L - O - S$.}
\KwOut{Grounded answer $\widehat{y}$ and support set $\widehat{G}$, or $\bot$ if no answer is submitted.}

$b \gets B$,\; $W, \mathcal{E}, D, V, H \gets \varnothing$,\;
$N = (c, f, g, a, \mathcal{P}, u) \gets (\bot, \bot, \bot, \mathrm{unknown}, \varnothing, \bot)$ \tcp*{init (\cref{eq:note})}

\For{step $t = 1, 2, \dots$ while $b > 0$}{
  Form $\widetilde{N}_t$ from $N$ and reread coordinates of each $\rho \in \mathcal{P}$ satisfying $\operatorname{Valid}(e_\rho, W)$ (\cref{eq:valid_pred})\;
  $C_t \gets \Pi_{\mathrm{proj}}(q, H, V, \widetilde{N}_t)$ (\cref{eq:prelim_proj}); evict oldest interaction blocks from $C_t$ as needed, keeping $W, \mathcal{E}, D$ intact\;
  Charge any fallback compaction calls to $b$, reserving the final slot ($b \ge 1$)\;
  \lIf{$b = 1$ or an early stop triggers}{disable tools and request a final answer in $C_t$}
  \lIf{$I_t(C_t) > L - O - S$}{\Return $\bot$}
  $V \gets \{e \in \mathcal{E} : \operatorname{Valid}(e, W) \land \operatorname{Present}(e, C_t)\}$ \tcp*{active view (\cref{eq:active-view})}
  $z \gets \operatorname{Actor}(C_t)$, \quad $b \gets b - 1$\;
  \lIf{$z$ is a direct answer or a valid \tool{submit\_answer} call}{\Return $(\widehat{y}, \widehat{G})$ from $z$}
  \lIf{tools are disabled}{\Return $\bot$}

  \BlankLine

  \uIf{$z$ is cached or blocked}{
    Use the cached result or record the error without executing $z$\;
  }
  \uElseIf(\oneabbr{}){$z$ requests evidence}{
    \uIf{$z$ requests retrieval with query $q_t$}{
      Store retrieved documents in $W$ and extract top-$K_{\mathrm{win}}$ query-guided windows within $B_{\mathrm{win}}$ tokens (\cref{eq:entry_window})\;
    }
    \lElse{inspect $W$ or recover text via $\operatorname{Deref}(\rho, \Delta\ell, \Delta r)$ (\cref{eq:deref}) for $\rho \in D$, even if $\rho \notin \rho(V)$}
    Register each verified span $e = (d, h, \ell, r, x, \rho)$ in $\mathcal{E}$ and $\rho$ in $D$ (\cref{eq:span,eq:valid_pred}); include $x$, $\rho$, and coordinates in the result\;
  }
  \uElseIf(\twoabbr{}){$z$ proposes a \tool{research\_note} update $\Delta_t$ and $\operatorname{Adm}(\Delta_t)$ holds \textnormal{(\cref{eq:note_adm})}}{
    \lIf{$c(\Delta_t) \ne c$}{$N \gets \mathcal{R}(N)$ \tcp*{scoped reset (\cref{eq:candidate-reset})}}
    $N \gets N \oplus \Delta_t$ \tcp*{state merge (\cref{eq:candidate-update})}
  }
  \lElse{record an error and keep $N$ unchanged}

  Append $z$ and its result to $H$\;
}
\Return $\bot$\;
\end{algorithm2e}
\endgroup

\noindent
In \cref{alg:eci}, \oneabbr{} preserves every span's pointer in $D$ and source document in $W$ after the span leaves the active view $V$, so any valid pointer can be dereferenced verbatim via $\operatorname{Deref}(\rho, 0, 0)$ (\cref{eq:deref}).
\twoabbr{} admits an update $\Delta_t$ only when its schema is valid and every cited pointer belongs to $D$ and passes provenance verification (\cref{eq:note_adm}).
Upon a candidate switch ($c(\Delta_t) \ne c$), the controller applies $\mathcal{R}$ before merging $\Delta_t$ (\cref{eq:candidate-update}), preserving the target $f$ and pointer registry $D$ while purging the previous candidate's gap, assessment, citations, and next-read intention from $N$.
\section{Additional Method Details}
\label{sec:app_method}

\paragraph{Query-guided entry window scoring and budget.}
From the top-$K_{\mathrm{cand}}$ retrieved documents in $W_t$, S-AEV tokenizes the question $q$ and active query $q_t$ into a filtered lexical term set $\mathcal{T}(q,q_t)$.
For each candidate document $d$ split into lines $\{l_{d,1},\ldots,l_{d,M_d}\}$, S-AEV selects the line with the highest lexical overlap (breaking ties by earliest index) and extracts a character window around its start offset $o_d^*$:
\begin{equation}
\begin{aligned}
m_d^* &= \arg\max_{m}\; \bigl|\operatorname{Terms}(l_{d,m})\cap\mathcal{T}(q,q_t)\bigr|, \\
\ell_d &= \max(0, o_d^*-\delta_{\mathrm{pre}}), \\
r_d &= \min(|T_d|, o_d^*+\delta_{\mathrm{post}}),
\end{aligned}
\label{eq:entry_window}
\end{equation}
where $\delta_{\mathrm{pre}}$ and $\delta_{\mathrm{post}}$ control the surrounding span width.
S-AEV ranks the resulting candidate windows, retains the top-$K_{\mathrm{win}}$ within token budget $B_{\mathrm{win}}$, and registers each span via \cref{eq:span}.

\paragraph{Actor tool interfaces.}
In our implementation, the actor dereferences pointers $\rho\in D_t$ via \tool{read}, \tool{workspace\_search}, or anchor-checked \tool{evidence\_navigate}, updates candidate state via \tool{research\_note}, and terminates with a grounded final submission via \tool{submit\_answer}.
\section{Case Study}
\label{app:case-study}
\begingroup
\newtcolorbox{tethercasebox}[1]{enhanced,breakable,colback=black!2,
colframe=black!45,boxrule=0.5pt,arc=1mm,left=2mm,right=2mm,
top=1mm,bottom=1mm,fonttitle=\small\bfseries,title={#1},
title after break={#1 (continued)},
before skip=4pt,after skip=4pt,fontupper=\fontsize{9}{10.5}\selectfont}

We present two representative success cases from our Qwen3.8-27B evaluation to illustrate how \oursabbr{} resolves \emph{progress amnesia}, \emph{hypothesis contamination}, and \emph{evidence evaporation} across both long-horizon web search (BrowseComp-Plus) and multi-hop encyclopedic reasoning (HotpotQA).

\subsection{Converting Acquired Evidence into Decisions under Multi-Clue Search}
\label{app:case-bcp}
We first examine a multi-clue BrowseComp-Plus query requiring iterative verification across several temporal and biographical constraints.
While DR-DCI acquires most of the gold evidence documents in its external workspace, it stalls without producing a final answer; ACON fails to retrieve any gold evidence.
By tethering verbatim views in S-AEV to candidate-scoped verification state in C-SSU, \oursabbr{} achieves complete evidence coverage and converts its workspace into the exact answer.

\begin{tethercasebox}{Query: Identifying a 1966 Duo's Third Album}
In 1966, a band was formed after two individual artists performed a cover song in a nightclub, erupting the audience. With their debut album, the duo/band won an award sometime between 1966 and 1970, inclusive. After releasing their second album, they went to London to try their luck but were refused work permits. One of the band members was a singer, songwriter, producer, and magazine editor. The other member was previously part of a band formed in 1961 but disbanded in 1964. The duo released their third album in the early 1970s. Please provide the name of their third album.

\smallskip
\textbf{Ground truth:} World Of The Dream Merchants.
\end{tethercasebox}

\begin{center}
\small
\renewcommand{\arraystretch}{1.12}
\begin{tabular}{@{}lccc@{}}
\toprule
 & ACON & DR-DCI & \oursabbr{} \\
\midrule
Task outcome & Incorrect & Incorrect & Correct \\
Document E-Rec & 0.00 & 0.83 & 1.00 \\
Terminal status & Empty output & Stalled / empty & Valid answer \\
\bottomrule
\end{tabular}
\end{center}

\begin{tethercasebox}{Baselines (ACON \& DR-DCI): Recorded Outputs}
\textbf{ACON:} Fails to surface the target duo during search ($\text{E-Rec}=0.00$) and terminates with an empty output.

\smallskip
\textbf{DR-DCI:} Successfully pulls $83\%$ of the gold evidence documents into its local workspace ($\text{E-Rec}=0.83$), but loses track of verified constraints across unscoped conversation resets and stalls without emitting a final answer.
\end{tethercasebox}

\begin{tethercasebox}{\oursabbr{}: Grounded Execution and Final Answer}
\textbf{Evidence acquisition (S-AEV):} Query-guided entry windows surface candidate biographical and discography records across the web corpus, enabling verbatim dereferencing of formation year (1966), debut award window (1966--1970), London work-permit refusal, and individual member histories ($\text{E-Rec}=1.00$).

\smallskip
\textbf{Scoped verification (C-SSU):} Candidate-scoped state updates bind each verified clue and remaining gap to the active duo hypothesis, cleanly discarding well-known 1960s decoys without contaminating the active verification state.

\smallskip
\textbf{Final answer:} \texttt{The World Of The Dream Merchants}
\end{tethercasebox}

\noindent\textbf{Takeaway.}
This episode highlights the gap between merely \emph{fetching} evidence and \emph{converting} it into a grounded decision.
Even when an external workspace already contains $83\%$ of the required documents (as in DR-DCI), unscoped resets erase verification progress; tethering verbatim handles to scoped state enables \oursabbr{} to finish reliably with $100\%$ evidence recall.

\subsection{Recovering Deep-Ranked Bridge Entities via Verbatim Entry Windows}
\label{app:case-hotpot}
Our second case comes from HotpotQA, where resolving a two-hop question depends on recovering a ship-renaming record buried below top-ranked search snippets.
Here, ACON misses the bridge entity and falsely rejects the premise of the question, whereas \oursabbr{} surfaces the buried bridge through S-AEV and cites both supporting documents accurately.

\begin{tethercasebox}{Query: Tracing a Renamed Ship's Revolutionary War Connection}
What army did the namesake of the ship launched as the M\"unchen in 1930 fight in during the American Revolutionary War?

\smallskip
\textbf{Ground truth:} Continental Army.
\end{tethercasebox}

\begin{center}
\small
\renewcommand{\arraystretch}{1.12}
\begin{tabular}{@{}lccc@{}}
\toprule
 & ACON & DR-DCI & \oursabbr{} \\
\midrule
Task outcome & Incorrect & Incorrect & Correct \\
Document S-F1 & 0.00 & 0.00 & 1.00 \\
Bridge entity recovered & No & No & Yes \\
\bottomrule
\end{tabular}
\end{center}

\begin{tethercasebox}{Baselines (ACON \& DR-DCI): Recorded Outputs}
\textbf{ACON:} \emph{``Premise unsupported: the ship `M\"unchen' is named after the city of Munich, which\ldots''} (misses the renaming record and cites an irrelevant document; $\text{S-F1}=0.00$).

\smallskip
\textbf{DR-DCI:} Fails to isolate the bridge entity in the workspace and terminates with an empty output ($\text{S-F1}=0.00$).
\end{tethercasebox}

\begin{tethercasebox}{\oursabbr{}: Grounded Execution and Final Answer}
\textbf{Hop 1 (S-AEV entry window):} A query-guided entry window exposes a rank-nine passage stating that the ship launched as \emph{M\"unchen} in 1930 was later renamed \emph{General von Steuben}.

\smallskip
\textbf{Hop 2 (verbatim dereferencing):} Following the resolved bridge entity, \oursabbr{} retrieves and inspects the corresponding biography of Baron von Steuben, confirming his service in the Continental Army during the American Revolutionary War while retaining both gold supporting documents ($\text{S-F1}=1.00$).

\smallskip
\textbf{Final answer:} \texttt{The Continental Army}
\end{tethercasebox}

\noindent\textbf{Takeaway.}
When decisive bridge facts lie outside top-five snippets, lossy compression agents like ACON prematurely conclude that the query premise is invalid.
By exposing compact, query-anchored entry windows over deeper candidates and preserving exact document handles, \oursabbr{} bridges both hops cleanly and achieves perfect document-level support attribution.

\endgroup

\section{Limitations}
\label{app:limitations}
Following standard conventions in reproducible search and multihop question answering benchmarks, our study focuses on single-agent English tasks that require concise textual answers and document-level evidence attribution. A natural direction for future work is extending \oursabbr{} to broader settings, including multilingual knowledge bases with cross-lingual evidence linking, open-ended analytical report generation, and collaborative investigations where specialized agents share a unified provenance registry while keeping their hypothesis scopes isolated.

Furthermore, while static offline corpora are essential for fair and controlled comparisons across methods, they leave out two practical dimensions that are difficult to capture in academic benchmarks. The first involves dynamic, continuously changing environments, such as the live web or proprietary enterprise repositories governed by strict access and privacy controls. The second involves longitudinal studies with domain experts to measure verification speed, trust calibration, and downstream decision quality in practice. Developing versioned provenance handles for live environments and conducting field evaluations with professional analysts remain valuable avenues beyond offline benchmarking.

\section{Broader Impact}
\label{app:broader-impact}
In high-stakes, knowledge-intensive domains such as legal discovery, regulatory compliance auditing, clinical literature synthesis, financial due diligence, and investigative journalism, practitioners must synthesize subtle details scattered across hundreds of lengthy documents. In these settings, a single omitted qualifier or conflated entity can invalidate an entire conclusion. By preserving exact, dereferenceable links to raw source passages and cleanly isolating verification states across competing hypotheses, \oursabbr{} bridges the gap between autonomous search agents and audit-ready decision support. This shifts the role of these systems from opaque answer generators to transparent investigative assistants whose claims can be checked directly against primary records.

More broadly, this work encourages an architectural shift in how long-horizon LLM agents manage bounded context windows. Rather than treating context limits purely as a lossy text compression problem, \oursabbr{} reframes agent memory using two classical systems principles: pass-by-reference addressing, which mirrors virtual memory handles, and lexically scoped state transitions, which mirror structured state isolation in programming languages. This perspective encourages future agentic systems to treat auditability, reversibility, and epistemic hygiene as core architectural properties rather than afterthoughts. At the same time, because verbatim provenance reflects the quality and timeliness of the underlying corpus, responsible deployment requires pairing provenance-anchored architectures with strong source governance, access controls, and human oversight.

\end{document}